\documentclass[11pt,a4paper]{article}

\usepackage{wrapfig}
\usepackage[T1]{fontenc}
\usepackage[utf8]{inputenc}
\usepackage{lmodern}
\usepackage{microtype}
\usepackage[a4paper,left=22mm,right=22mm,top=30mm,bottom=30mm,
  headheight=40pt,headsep=19pt,footskip=30pt]{geometry}
\usepackage{xcolor}
\usepackage{colortbl}
\definecolor{reportnavy}{HTML}{183451} % paper title: deep navy
\definecolor{reportrule}{gray}{0.5}
\usepackage{graphicx}
\usepackage{fancyhdr}
\usepackage{titlesec}
\usepackage{amsmath,amssymb,bm}
\usepackage{booktabs,multirow,tabularx}
\usepackage{caption,subcaption}
\usepackage{algorithm}
\usepackage{algpseudocode}
\usepackage{enumitem}
\usepackage[numbers,square,sort&compress]{natbib}
\setcitestyle{numbers,square,citesep={,}}
\definecolor{citeblue}{HTML}{2459A6}
\usepackage[
    colorlinks=true,
    citecolor=citeblue,
    linkcolor=black,
    urlcolor=black
]{hyperref}
\usepackage[capitalise,noabbrev]{cleveref}

\renewcommand{\thesection}{\arabic{section}}
\titleformat{\section}{\normalfont\fontsize{13}{16}\selectfont\bfseries\color{reportnavy}}{\thesection.}{0.55em}{}
\titleformat{\subsection}{\normalfont\normalsize\bfseries}{\thesubsection.}{0.55em}{}
\titleformat{\subsubsection}[runin]{\normalfont\normalsize\bfseries}{\thesubsubsection.}{0.55em}{}[.]
\titlespacing*{\section}{0pt}{1.05\baselineskip}{0.35\baselineskip}
\titlespacing*{\subsection}{0pt}{0.65\baselineskip}{0.20\baselineskip}
\titlespacing*{\subsubsection}{0pt}{0.65\baselineskip}{0.5em}
\setlist{nosep,leftmargin=*}

\newcommand{\PaperTitle}{OrbitVLN: Circular Spatial Reasoning for Panoramic Vision-and-Language Navigation}
\newcommand{\RunningTitle}{OrbitVLN: Circular Spatial Reasoning for Panoramic Vision-and-Language Navigation}
\newcommand{\PaperAuthors}{%
  Zihao Xin\textsuperscript{1},
  Wentong Li\textsuperscript{1,\dag,\textdaggerdbl},
  Ning Zhang\textsuperscript{2},
  Xuqi Yang\textsuperscript{2},
  Ziyuan Huang\textsuperscript{1},
  Bin Wang\textsuperscript{3}, \\ 
  Jie Qin\textsuperscript{1},
  Sheng-Jun Huang\textsuperscript{1,\dag}}
\newcommand{\PaperAffiliations}{%
  \textsuperscript{1}Nanjing University of Aeronautics and Astronautics\\ 
  \textsuperscript{2}Beijing Institute of Technology \\
 \textsuperscript{3}Nanyang Technological University
  }

\newcommand{\PaperNotes}{
  \textsuperscript{\textdaggerdbl}Project Lead,~~
\textsuperscript{\textdagger}Corresponding authors
}

\newcommand{\ProjectURL}{https://allenxinn.github.io/OrbitVLN}
\newcommand{\NUAALogoFile}{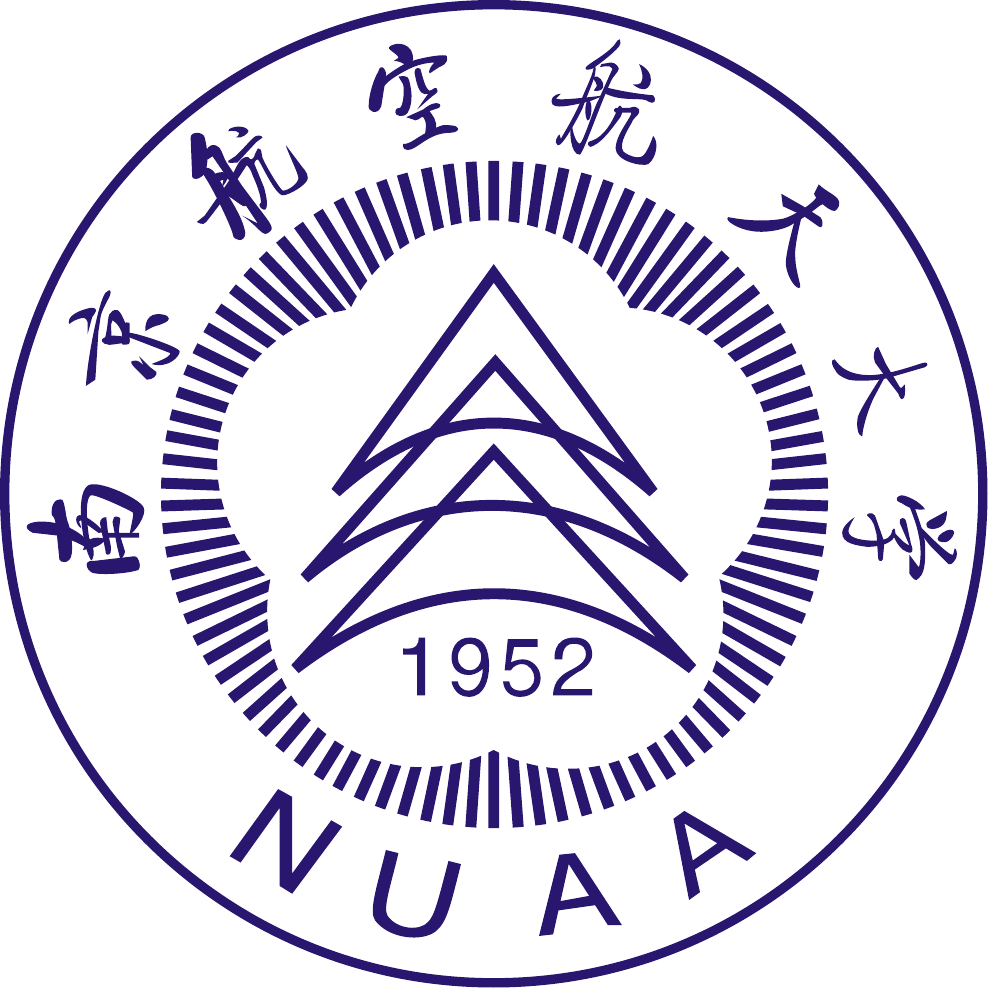}
\newcommand{\BITLogoFile}{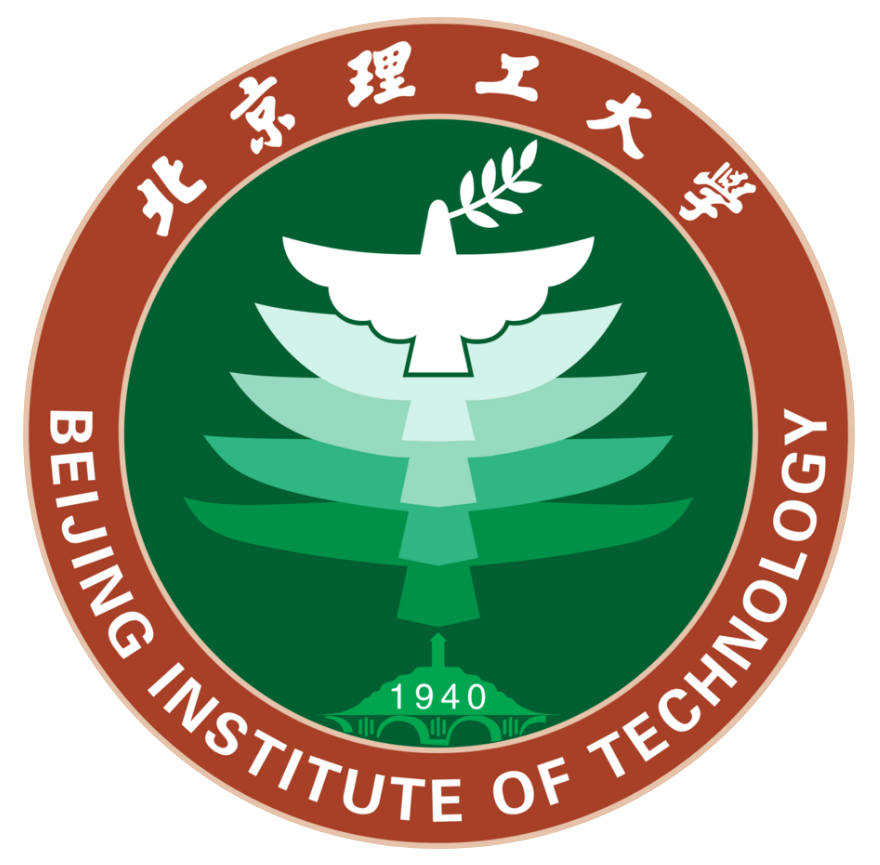}
\newcommand{\NTULogoFile}{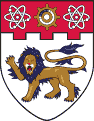}
\newcommand{\HeaderLogoHeight}{33pt}
\newcommand{\FirstPageFooter}{}

\newcommand{\HeaderEmblem}[2]{%
  \IfFileExists{#1}{\raisebox{-0.5\height}{\includegraphics[height=\HeaderLogoHeight,keepaspectratio]{#1}}}%
  {\raisebox{-0.5\height}{\sffamily\bfseries\color{reportnavy}#2}}}
\newcommand{\ReportLogoPair}{%
  \HeaderEmblem{\NUAALogoFile}{NUAA}\hspace{12pt}%
  \HeaderEmblem{\BITLogoFile}{BIT}\hspace{10pt}
  \HeaderEmblem{\NTULogoFile}{NTU}%
  }

\fancypagestyle{firstpage}{%
  \fancyhf{}%
  \fancyhead[R]{\ReportLogoPair\rule[-\dimexpr\HeaderLogoHeight/2+3pt\relax]{0pt}{0pt}}%
  \fancyfoot[L]{\footnotesize\FirstPageFooter}%
}

\makeatletter
\renewcommand{\maketitle}{%
  \thispagestyle{firstpage}%
  \noindent{\color{reportnavy}\bfseries\fontsize{18}{22}\selectfont\PaperTitle\par}%
  \vspace{15pt}%
  \noindent{\small\bfseries\PaperAuthors\par}%
  \vspace{-5pt}%
  \noindent{\fontsize{10}{12}\selectfont\PaperAffiliations\par}%
  \vspace{-6pt}%
  \noindent{\fontsize{10}{12}\selectfont\PaperNotes\par}%
  \vspace{-2pt}%
  \noindent{\fontsize{10}{12}\selectfont\expandafter\url\expandafter{\ProjectURL}\par}%
  \vspace{19pt}%
}
\renewenvironment{abstract}{%
  \par\noindent\begingroup\fontsize{10}{13.2}\selectfont
  \setlength{\parindent}{0pt}\setlength{\parskip}{0pt}%
  \textbf{Abstract:}\par\noindent\ignorespaces
}{\par\endgroup\vspace{0.7\baselineskip}}
\makeatother
\hypersetup{pdftitle={\PaperTitle}}

\begin{document}
\maketitle

\begin{abstract}
Most Vision-and-Language Navigation (VLN) methods rely on limited forward-facing views, requiring robots to move to observe other directions and risking missed navigation cues outside the field of view. 
% so robots must move to perceive  other directions and may miss critical navigation cues outside their field of view. 
Panoramic vision captures the circumferential coverage at a single robot pose yet introduces visual redundancy, computational overhead, semantic ambiguity across directions, and discrepancies between visual and geometric  representations.  To address these challenges, we propose OrbitVLN, a skill-orchestrated, edge-deployable panoramic VLN framework that integrates
% for panoramic VLN that enables efficient navigation via the integration of 
circular spatial reasoning, active panoramic perception, and modular skill execution. 
Specifically, OrbitVLN organizes the navigation process into three collaborative layers including perception, planning, and control coordinated by a high-level vision-language model (VLM).  This design allows the VLM to focus on instruction understanding, spatial reasoning, and task-driven skill orchestration, while delegating low-level visual processing, geometric goal localization, and motion execution to specialized skills. To balance visual coverage and inference cost, we introduce Adaptive Panorama Querying (APQ), 
% an active perception mechanism that follows 
a forward-first, panorama-on-demand perception strategy. Based on the instruction, historical context, and forward visual cues, the VLM autonomously determines whether to request a panorama at the same robot pose. 
By anchoring spatial reasoning to the forward view and supplementing it with circumferential evidence when necessary, APQ reduces redundant visual input while providing more spatial information for key navigation decisions. By decoupling high-level semantic navigation from low-level sensor processing and robot-specific kinematics, OrbitVLN provides a scalable VLN framework across sensor configurations and robotic platforms.
\end{abstract}

\section{Introduction}
\label{sec:intro}
Vision-and-Language Navigation (VLN) requires an agent to continuously interpret visual observations, infer spatial relationships, and execute navigation actions in an unfamiliar environment according to natural language instructions~\cite{navfom, navgpt}. Most VLN systems~\cite{cvpr2026decovln, xin2026agentvln, dualvln, streamvln, internvla-n1, cheng2024navila, janusvln} primarily rely on forward-facing monocular cameras or other sensors with limited fields of view (FOVs), making their spatial perception capabilities inherently constrained by the camera's viewing range. Consequently, an agent must not only determine which navigation action to take but also rotate or move the robot to acquire environmental information outside its current view. This coupling between perception and motion increases the complexity of navigation decisions and makes agents prone to overlooking critical landmarks beyond their current visual coverage.

However, broader visual coverage alone does not guarant more accurate or efficient navigation. 
Panoramic VLN presents three challenges:  (1) \textbf{Trade-off between coverage, visual details, and computational budget.} Under a fixed computational budget, wider coverage inevitably reduces the local angular resolution. Preserving visual details requires additional image sampling and incurs additional overhead.  Thus, retaining circumferential evidence while reliably recognizing distant landmarks and fine-grained structures requires balancing visual coverage against the
 computational budget. (2) \textbf{Semantic ambiguity in circumferential visual evidence.} Although the panoramic field of view $\Omega_{2\pi}$ expands the coverage of potential navigation cues, it also exposes the model to distractors from other directions. 
% that are irrelevant to the instruction.
% genuine but instruction-irrelevant distractors from other directions. 
The model must interpret these cues in light of the navigation instruction and historical context, rather than relying on treating local semantic matches as direct evidence of the correct direction. (3) \textbf{Mapping panoramic images to actionable spatial targets.} When a panoramic observation $o_t^{\mathrm{pano}}$ is represented as an equirectangular projection (ERP) image $P_t\in\mathbb{R}^{H\times W\times3}$, its horizontal coordinates encode periodic azimuthal directions, while pixel distances in two-dimensional image do not directly correspond to spatial distances in three-dimensional space. The adjacency across image seams, discrepancies between the camera and robot-body orientations, and the inability to infer target distances from pixel coordinates alone create a representational gap between visual localization and motion control. A navigation system must therefore transform language-relevant visual locations into geometrically interpretable and reachable targets in the observation frame of robot. 

\begin{wrapfigure}{r}{0.60\textwidth}
    \centering
    \vspace{-0.3cm}
    \includegraphics[width=\linewidth]{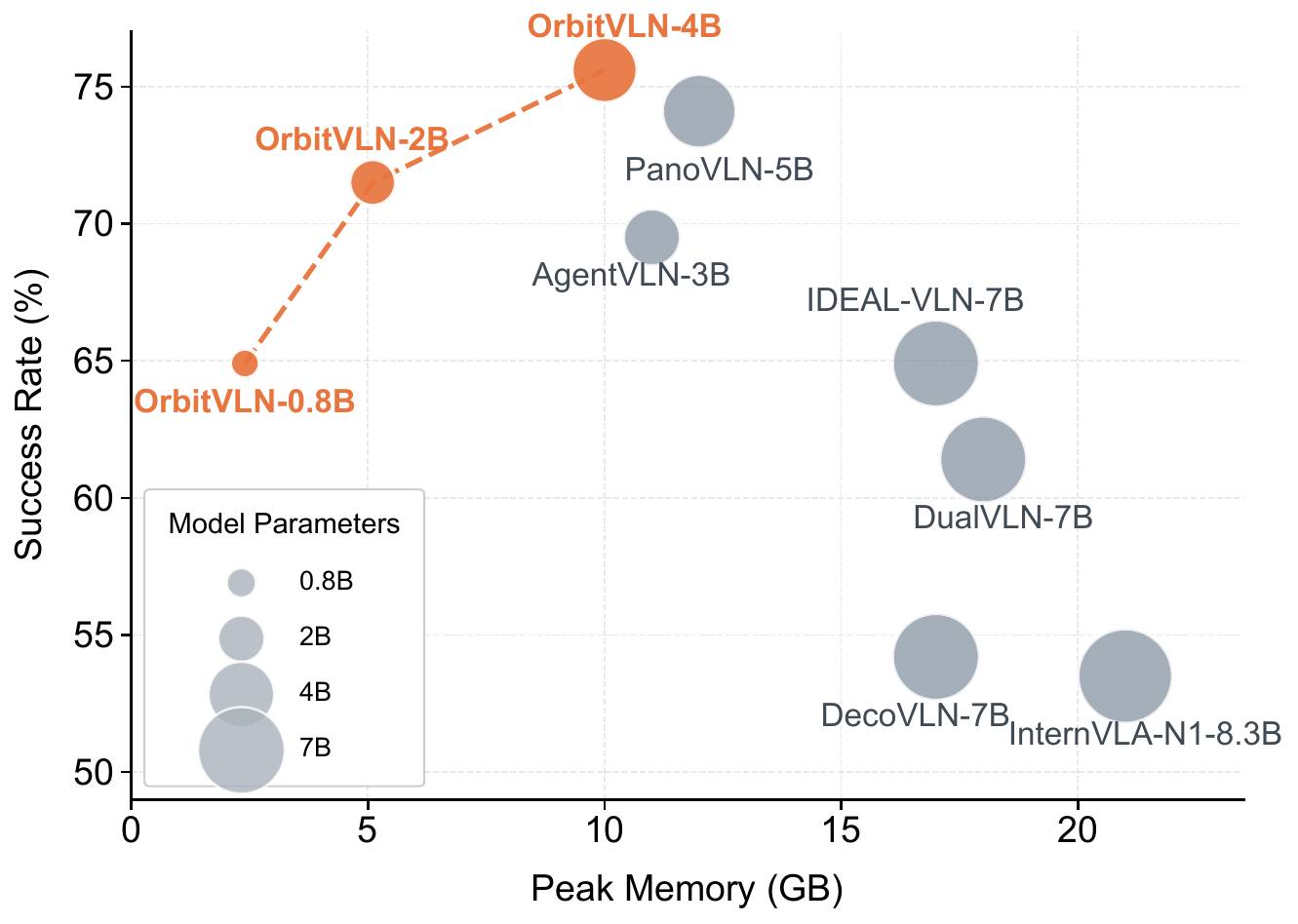}
    \caption{Comparison of navigation performance and computational efficiency on the RxR-CE Val-Unseen split. 
    OrbitVLN achieves a superior trade-off between navigation success rate, model size, and peak GPU memory consumption, demonstrating its potential for resource-constrained robotic deployment.}
    \label{fig:model_mem_sr}
    \vspace{-0.23cm}
\end{wrapfigure}

To address these challenges, we propose \textbf{OrbitVLN} as shown in ~\cref{fig:model_mem_sr}, a skill-orchestrated, edge-deployable framework for panoramic VLN. Unlike conventional paradigms that directly feed raw panoramic images into a VLM and require it to generate robot motion commands in an end-to-end manner, OrbitVLN organizes navigation as a closed-loop system coordinated by a high-level VLM and executed through multiple specialized and composable skills. Its central idea is to decompose the navigation task into three collaborative layers--perception, planning, and control, and decouple high-level semantic reasoning from low-level environmental interaction through unified skill interfaces. With this design, the VLM no longer needs to directly process all low-level sensor details or generate control commands tied to a specific robotic platform. Instead, it focuses on instruction understanding, spatial reasoning, and task-driven skill orchestration.

Between perception and navigation decision-making, we further introduce Adaptive Panorama Querying (APQ) to address the trade-off between panoramic visual coverage and inference cost. APQ follows a ``\textit{Forward-first, Panorama-on-demand}" active perception strategy. During navigation, the forward-facing view serves as the default input for routine decision-making. Based on the current instruction, historical context, and forward visual evidence, the VLM autonomously determines whether an additional panoramic observation is required. By combining forward-direction anchoring with on-demand visual expansion, this mechanism transforms panoramic perception from a continuous, high-cost visual input into a task-driven active perception process. It reduces redundant visual tokens and inference overhead while preserving the circumferential spatial information required at critical decision points.

Furthermore, OrbitVLN establishes consistency between visual decisions and robot execution through geometry-aware skill interfaces. Perception skills support different visual acquisition systems, including fisheye cameras and camera arrays, and unify their raw observations into an ERP representation through calibration and projection transformations. Control skills execute finite-length path segments and trigger new high-level decisions upon receiving updated environmental observations, thereby establishing a continuous perception–reasoning–execution loop. This skill abstraction provides strong modularity and extensibility: different sensor configurations can be integrated into a unified navigation interface by replacing the corresponding perception skills, while different robotic platforms can be accommodated by adapting their respective planning and control skills to platform-specific geometric constraints and kinematic characteristics, without modifying the high-level semantic navigation architecture.

In summary, OrbitVLN not only expands a robot's environmental perception range at a single pose through panoramic vision, but also transforms panoramic information into geometrically consistent and executable navigation decisions through active observation selection, circular spatial reasoning, and skill orchestration. Our main contributions are summarized as follows:
\begin{itemize}
    \item 
    We propose OrbitVLN, a skill-orchestrated, 
    edge-deployable framework for circular spatial reasoning that decouples high-level semantic navigation from sensor-dependent perception and robot-specific execution, enabling efficient closed-loop panoramic VLN.
    % edge-deployable framework that combines active observation selection with modular skill orchestration to enable circular spatial reasoning in closed-loop panoramic navigation.
    % skill-orchestrated, edge-deployable framework for circular spatial reasoning.  It integrates active observation selection and modular skill execution into a closed-loop panoramic navigation framework.
    % A skill-orchestrated, edge-deployable framework for circular spatial reasoning. 
    \item We establish a geometry-aware navigation interface that explicitly aligns panoramic visual observations with robot-centric spatial representations and executable navigation goals, enabling unified navigation across diverse sensing configurations and robotic platforms.
    
    \item 
    % We introduce an adaptive panoramic perception mechanism. Adaptive Panorama Querying, which substantially reduces inference overhead while mitigating directional disorientation during navigation.
    We introduce Adaptive Panorama Querying (APQ), a forward-first, panorama-on-demand strategy that substantially reduces inference overhead by querying panoramic views only when needed and mitigating directional disorientation during navigation.
    % uses the forward view as a stable directional reference.
    \item 
    OrbitVLN achieves leading success rates   of 76.1\% and 75.6\% on R2R-CE and RxR-CE, respectively,  without additional navigation datasets. With scalable 
    model sizes ranging from 0.8B to 4B, OrbitVLN supports efficient onboard inference and is successfully deployed 
    on both quadrupedal and humanoid robots.
    % Extensive experiments on the unseen validation splits of R2R-CE and RxR-CE show that OrbitVLN achieves the leading navigation performance.
\end{itemize}

\section{Related Work}
\label{relatedwork}

\subsection{Vision-and-Language Navigation}
In recent years, VLN research has gradually shifted from instruction following on discrete navigation graphs toward continuous control~\cite{navfom, navgpt}, long-horizon decision-making~\cite{cvpr2026decovln, idealvln, streamvln, scaffoldnav}, spatial  and geometric learning~\cite{jiang2026geoscaffold,liu2026span}, and tool-calling navigation agents~\cite{xin2026agentvln,zhang2026supernav,wang2026scoutnav,li2026agenticnav, chen2026harnessvln, scoutnav}.
% and real-world robotic deployment~\cite{xin2026agentvln}.  
StreamVLN~\cite{streamvln} balances real-time responsiveness and historical context retention through fast–slow dual-stream modeling and a sliding-window KV cache. DualVLN~\cite{dualvln} introduces a fast–slow system architecture, in which a generative model continuously produces navigation trajectories at a high frequency, achieving better performance and efficiency than single-system architectures. AgentVLN~\cite{xin2026agentvln} is the first work to introduce a VLM-as-brain architecture that  delegates low-level environmental interactions to specialized tools, facilitating efficient onboard inference and cross-platform robotic deployment.
% for VLN task, enabling edge deployment of VLN across different robotic platforms. 
% AgentVLN [30] introduces a VLM-as-brain architecture that delegates low-level environmental interactions to specialized tools, facilitating efficient onboard inference and cross-platform robotic deployment.
Existing VLN approaches predominantly focus on single-view navigation systems~\cite{efficientvln, internvla-n1,guo2026awarevln,idealvln}, partly due to the substantial representational gap between panoramic images and conventional perspective images, which makes panoramic scene understanding challenging for existing VLMs~\cite{qwen35, qwen3_vl,li2026sparsity,yuan2025pixelrefer}. Moreover, redundant visual cues across different directions may introduce semantic interference and spatial ambiguity. These limitations motivate us to integrate panoramic perception with spatial reasoning and modular skill execution, enabling efficient and deployable VLN task.

\subsection{Panoramic Vision for Robot}
Panoramic vision enables robots to observe their surrounding environments from all directions at a fixed pose, reducing the need for additional rotational movements to discover landmarks or passages outside the current field of view. OmniSLAM leverages omnidirectional stereo observations from multiple fisheye cameras to achieve localization and dense mapping \cite{won2020omnislam}. Subsequent work combines back-to-back dual-fisheye cameras with inertial measurements to achieve real-time omnidirectional visual-inertial SLAM \cite{xie2024omnidirectional}. In VLN, Speaker-Follower represents panoramic observations as multiple discrete views and selects neighboring nodes on a predefined navigation graph \cite{fried2018speaker}. Hong et al. \cite{hong2022bridging} further leverage multi-directional RGB-D observations to predict navigable waypoints, extending high-level action selection to continuous environments. ETPNav~\cite{an2023etpnav} predicts waypoints online and constructs a dynamic topological map, decoupling global language-guided planning from local obstacle-avoidance control. BEVBert~\cite{bevbert} fuses multi-view observations into a local metric map and combines it with a global topological map for multimodal pretraining, enhancing spatial perception and long-range planning. Such methods typically use RGB-D observations from multiple orientations to approximate panoramic perception, leveraging visual encoders, waypoint predictors, or explicit maps to transform panoramic visual information into structured spatial representations. Their strength lies in effectively decoupling instruction comprehension, environmental geometry perception, and motion control; however, their reliance on panoramic depth observations, pose estimation, and candidate waypoint generation quality limits the deployment of some approaches on real robots. PanoVLN~\cite{panovln} incorporates long-horizon action prediction to investigate navigation decision-making with panoramic observations.

\section{Method}
\label{sec:method}

\subsection{Panoramic Vision-and-Language Navigation}
% \vspace{-3mm}

Vision-and-Language Navigation requires an agent to continuously acquire visual evidence, execute navigation actions, and determine task completion in an unfamiliar environment according to natural language instructions. The observation field of view (FOV) determines how an agent acquires environmental information and how perception is coupled with motion. Conventional agents with limited FOVs must change their viewing directions through robot motion to progressively acquire environmental information from different directions. In contrast, panoramic agents can simultaneously capture complete circumferential visual information, thereby reducing additional exploratory movements caused by FOV limitations.

Let $\mathbf{x}_t=(\mathbf{p}_t,\mathbf{R}_t^{\mathrm{body}})$ denote the robot's position and orientation at time step $t$, $a_t$ the motion control action, and $o_t$ the visual observation. The navigation policy selects subsequent actions based on the instruction, previous observations, and action history:
$$
a_t\sim\pi(\cdot\mid L,o_{0:t-1},a_{0:t-1}).
$$
Let $\Omega_\alpha$ denote a forward-facing viewing region with a horizontal angular coverage of $\alpha$, and let $\Omega_{2\pi}$ denote a viewing region covering the entire circumference. The robot state transition and visual observation processes can be formulated as:
$$
\begin{aligned}
\mathbf{x}_{t+1}&=f(\mathbf{x}_t,a_t),\\
o_t^{\mathrm{mono}}&=g(\mathcal{E},\mathbf{x}_t;\Omega_{\alpha}),\\
o_t^{\mathrm{pano}}&=g(\mathcal{E},\mathbf{x}_t;\Omega_{2\pi}),
\qquad \Omega_\alpha\subset\Omega_{2\pi}.
\end{aligned}
$$
Here, $f$ describes the pose transition induced by an action, while $g$ describes the image formation process under a given pose and viewing region, including environmental occlusions. If a navigation cue is visible from the current pose but lies outside $\Omega_\alpha$, a monocular robot must rotate or move to change $\mathbf{x}_t$ before the cue can be incorporated into a subsequent observation. In this case, motion control serves two purposes simultaneously: advancing along the navigation path and expanding visual coverage. Visual evidence from different directions must therefore be accumulated and aligned across multiple time steps. In contrast, a panoramic robot can acquire observations from these directions without changing its position or orientation, allowing it to compare multiple potential passageways before entering an intersection. Panoramic coverage expands the visual evidence available at the same pose; regions occluded by obstacles may still require subsequent movement to become observable.

\begin{figure}[t]
  \centering
   \includegraphics[width=1.0\linewidth]{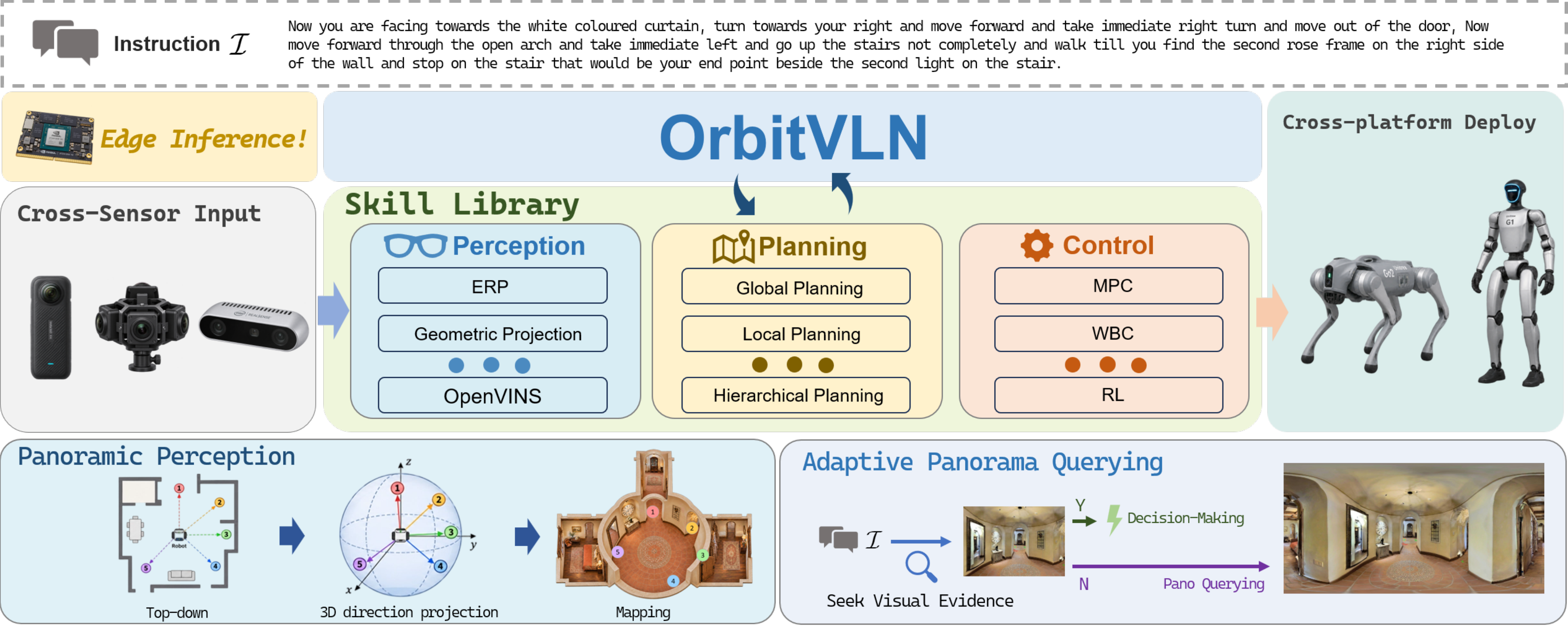}
   % \vspace{1mm}
   \caption{Overview of OrbitVLN. OrbitVLN adopts an edge-deployable, cross-platform architecture that decouples high-level navigation reasoning from sensor-dependent perception and robot-specific execution through three collaborative skill layers. Adaptive Panorama Querying adopts a forward-first, panorama-on-demand strategy: the VLM makes navigation decisions based on forward-facing visual evidence and selectively requests a panoramic observation at the same robot pose when additional circumferential information is required. Together, these components enable efficient panoramic spatial reasoning, modular skill orchestration, and cross-platform deployment.}
   \label{fig:frameword}
   \vspace{-2mm}
\end{figure}

For agents with limited FOVs, even when a navigation cue is physically visible from the current pose, the agent must rotate or move to change $\mathbf{x}_t$ if the cue lies outside its current viewing region. Consequently, motion control simultaneously serves path progression and visual exploration, while visual evidence from different directions must be accumulated and associated across time. In contrast, panoramic agents can simultaneously acquire visual information from different directions without changing the robot's position or orientation, enabling them to compare multiple potential navigation directions before entering an intersection. Thus, panoramic VLN transforms a problem that traditionally relies partly on rotational movements to acquire visual evidence into one of jointly interpreting and reasoning over circumferential visual evidence at the same location. We refer to this process as Circular Spatial Reasoning: the agent jointly analyzes landmarks, spatial structures, and traversable directions across different azimuthal orientations by integrating navigation instructions, historical route information, and the robot's body orientation, thereby determining the navigation direction consistent with the task objective.

Nevertheless, expanding the viewing range does not automatically lead to more accurate or efficient navigation. Challenges such as increased computational overhead, directional disorientation, and semantic ambiguity remain. To address these issues, we develop the OrbitVLN framework for circular spatial reasoning. Unlike conventional paradigms that directly feed raw panoramic images into a VLM and require it to generate robot actions in an end-to-end manner, OrbitVLN organizes navigation as a closed-loop system coordinated by a high-level VLM and executed through multiple composable skills. Its central idea is to encapsulate sensor-dependent visual processing, navigation goal localization, path planning, and robot motion control into specialized skills with unified interfaces. This allows the VLM to focus on instruction understanding, circular spatial reasoning, and task-driven skill orchestration, without continuously processing highly redundant panoramic visual information or directly generating control commands tied to a specific robotic platform.

Specifically, OrbitVLN adopts three collaborative skill layers: perception, planning, and control. The perception skills process raw sensor data and generate unified visual observations, navigation candidates, and their corresponding geometric information. Given the navigation instruction $L$, historical context $\mathcal{H}_t$, and current visual evidence, the VLM selects navigation candidates, localizes targets, or requests additional observations. The planning skills convert local goals specified by the high-level model into geometrically feasible paths, while the control skills generate corresponding motion commands according to the planned paths and robot states. A skill orchestrator invokes the appropriate skills based on the model's outputs and feeds the execution results back to the VLM, forming a continuous closed-loop navigation process.

This skill abstraction makes OrbitVLN inherently independent of specific sensor configurations and robotic platforms. At the perception layer, different sensor configurations can be integrated through corresponding perception skills and a unified interface, without modifying the high-level navigation decision architecture. The semantic targets and geometric navigation goals generated by the VLM follow a unified representation, while platform-specific kinematic constraints, control commands, and execution mechanisms are handled by the corresponding control skills. Different robotic platforms can therefore be accommodated by replacing the relevant control skills. As a result, OrbitVLN decouples high-level navigation reasoning from low-level sensor processing and robot motion execution, providing a scalable architectural foundation for unified navigation across multi-sensor and multi-platform robotic systems.

\subsection{Skill-Orchestrated Panoramic Navigation}
Skill-orchestrated panoramic navigation organizes the system into three layers: perception, planning, and control. The perception layer provides unified panoramic observations and their geometric correspondences. The planning layer converts model-specified local goals into reachable paths, while the control layer executes path segments and returns new observations. The model outputs candidate identifiers, target pixels, or observation requests, based on which the orchestrator invokes the corresponding skills. Consequently, high-level semantic decision-making does not require the model to directly generate base velocities or complete motion trajectories, allowing perception and execution backends to be adapted around the same interface.

The perception skills support various visual acquisition systems, including fisheye cameras and camera arrays, and unify their outputs into an ERP representation for VLM-based navigation reasoning. Taking a dual-fisheye camera system as an example, we first calibrate the intrinsic parameters of each lens and their relative extrinsic parameters. For each pixel in the ERP image, we then determine its corresponding spherical ray and transform this ray into the coordinate frame of each camera. The calibrated fisheye projection model is subsequently used to identify the corresponding sampling locations. In overlapping valid viewing regions, the projected images are fused through weighted blending to generate a unified circumferential image.

To unify image orientation with the robot's heading, we adopt a coordinate convention in which the right, upward, and backward directions correspond to the local $+x,+y,+z$ axes, respectively, with the robot's forward direction defined as $-z$. For zero-indexed pixel centers $(u,v)$, the spherical mapping of the ERP image is defined as:
$$
\phi=2\pi\frac{u+\tfrac12}{W},
\qquad
\vartheta=\pi\frac{v+\tfrac12}{H},
$$
$$
\mathbf{r}(u,v)=
\begin{bmatrix}
-\sin\phi\sin\vartheta\
\cos\vartheta\
\cos\phi\sin\vartheta
\end{bmatrix}.
$$
Here, $\phi$ denotes the periodic horizontal azimuth angle, while $\vartheta$ represents the polar angle measured downward from the upward direction. At the equator, the center of the ERP image corresponds to the robot's forward direction, the left and right quarter positions correspond to the robot's left and right directions, respectively, and the horizontal image seam is located behind the robot. This mapping establishes an explicit and continuous geometric correspondence between horizontal image coordinates and the robot's circumferential directions.

Based on the panoramic image and environmental geometric information, the perception module further extracts a set of navigation candidates:
$$\mathcal{C}_t=\{(i,\mathbf{w}_{t,i},\mathbf{p}_{t,i})\}$$where $i$ denotes the candidate index within the current observation, $\mathbf{w}{t,i}$ represents its position in world coordinates, and $\mathbf{p}{t,i}$ denotes its projected position in the original ERP image. These candidates are extracted from frontiers between explored and unexplored regions, and are further filtered according to geodesic reachability and inter-candidate spacing. We also project all candidate positions onto the ERP image as visual cues, enabling the model to make efficient navigation decisions based on the visualized candidates. Moreover, image cropping, resizing, and inverse coordinate mapping share the same geometric transformation to maintain consistency between visual prompts and executable targets.

When the current observation contains evidence satisfying the terminal conditions specified by the instruction, the model can directly output a target pixel rather than restricting the goal to existing explored frontiers. This pixel represents the target location selected by the model. Since the output pixel is defined in the actual decision image presented to the model, it must first be mapped back to the original ERP image through the inverse transformation. If the geometric backend provides a radial distance $d_t(u,v)$ along the corresponding unit ray, the target point in world coordinates can be recovered as:
$$
\mathbf{g}_t=\mathbf{o}_t+\mathbf{R}_t\bigl[d_t(u,v)\mathbf{r}(u,v)\bigr],
$$where $\mathbf{o}_t$ and $\mathbf{R}_t$ denote the camera position and rotation in the world coordinate frame, respectively. The ray mapping and depth map must follow consistent directional conventions. The planning layer then evaluates the validity and reachability of the candidate or back-projected target and generates a path from the current position to the local goal. After executing a finite-length path segment, the control layer triggers a new observation, allowing semantic decisions and execution errors to be continuously corrected.

% \section{Experiments}
% \label{sec:exp}

\subsection{Adaptive Panorama Querying}
Continuously feeding high-resolution panoramic images into a VLM generates a large number of visual tokens, resulting in substantial computational and memory overhead. This burden is further amplified by the accumulation of historical observations during long-horizon navigation. Meanwhile, the horizontal coordinates of ERP images are periodic, meaning that the two image boundaries are spatially adjacent. In addition, semantic information from multiple directions can introduce directional confusion and visual distractions unrelated to the current navigation objective. To address these issues, we propose Adaptive Panorama Querying, which uses the forward-facing view as the default entry point for navigation decisions while allowing the model to request a panoramic observation at the same pose when necessary. This mechanism combines circumferential perception with task-driven visual access.

Specifically, APQ follows a Forward-first, Panorama-on-demand observation strategy. During navigation initialization, the system acquires an initial panoramic image to establish the initial circumferential spatial context. APQ formulates observation selection as a binary decision $q_t\in\{0,1\}$, where $q_t=0$ indicates that the current forward-facing observation is sufficient for navigation decision-making, while $q_t=1$ indicates that a complete panoramic observation is requested. During navigation, the model predicts whether a panoramic query is necessary based on the current instruction, historical context $\mathcal{H}_t$, and forward visual evidence:
$$
q_t\sim \pi_{\theta}^{\mathrm{query}}\left(\cdot\mid L,\mathcal{H}_t,o_t^f\right).
$$
When $q_t=0$, the model directly generates a navigation decision based on the current forward-facing observation. Otherwise, the system retrieves the panoramic image $o_t^{\mathrm{pano}}$ corresponding to the current time step from the panoramic perception module and provides it to the model as supplementary visual evidence:

$$
y_t\sim
\begin{cases}
\pi_{\theta}^{\mathrm{nav}}
\left(
\cdot\mid L,\mathcal{H}_t,o_t^f
\right),
& q_t=0, \\
\pi_{\theta}^{\mathrm{nav}}
\left(
\cdot\mid L,\mathcal{H}_t,o_t^f,
o_t^{\mathrm{pano}}
\right),
& q_t=1,
\end{cases}
$$

APQ decomposes panoramic spatial understanding into two interrelated processes. First, the forward-facing observation establishes the current directional reference and local navigation state. Subsequently, the observation range is expanded according to the requirements of the current decision, allowing visual evidence from other directions to be compared and verified. This forward-anchoring mechanism helps alleviate directional ambiguity arising from the periodic representation of ERP images and enables the model to maintain a stable robot-centered spatial reference while expanding its visual coverage.

Furthermore, APQ explicitly introduces additional observable evidence into the current decision through panoramic queries. When the model cannot confidently determine the correct navigation direction, it can actively request supplementary visual information to directly verify lateral landmarks, adjacent passageways, and other potential navigation cues. Since the forward-facing and panoramic observations are acquired at the same time and from the same robot pose, the additional visual information can be associated with the current directional reference and historical context without requiring indirect inference from observations collected through motion across different steps.

Through this design, APQ dynamically balances the efficiency of forward-facing vision against the spatial perception capabilities of panoramic vision. Forward-facing observations support stable and low-cost routine navigation reasoning, while on-demand panoramic queries supplement critical circumferential evidence. Directional anchoring and visual evidence verification further improve the reliability of navigation decisions. Ultimately, APQ transforms panoramic perception from continuous visual input into a navigation-driven active perception process, enabling OrbitVLN to fully exploit panoramic spatial information while controlling visual token consumption and inference overhead.

\section{Experiments}

\begin{table}[t]
\centering
\setlength{\tabcolsep}{4pt}
\resizebox{\textwidth}{!}{
\begin{tabular}{lcccccccccccl}
\hline
\multirow{2}{*}{Method}               & \multicolumn{3}{c}{Observation}                                    & \multicolumn{4}{c}{R2R}                                       & \multicolumn{4}{c}{RXR}                                         & \multirow{2}{*}{Mem.$\downarrow$} \\ \cline{2-12}
                                      & RGB                  & Pano.                & Odo.                 & NE $\downarrow$ & OS$\uparrow$ & SR$\uparrow$ & SPL$\uparrow$ & NE $\downarrow$ & SR$\uparrow$ & SPL$\uparrow$ & nDTW$\uparrow$ &                       \\ \hline
HPN+DN~\cite{krantz2021waypoint}      &                      & \checkmark           & \checkmark           & 6.31            & 40.0         & 36.0         & 34.0          & -               & -            & -             & -              &    -                   \\
VLN BERT~\cite{hong2022bridging}      &                      & \checkmark           & \checkmark           & 5.74            & 53.0         & 44.0         & 39.0          & 8.98            & 27.0         & 22.6          & 46.7           &      -                  \\
CMA~\cite{hong2022bridging}           &                      & \checkmark           & \checkmark           & 6.20            & 52.0         & 41.0         & 36.0          & 8.76            & 26.5         & 22.1          & 47.0           &  -                      \\
Reborn ~\cite{an20221st}              &                      & \checkmark           & \checkmark           & 5.40            & 57.0         & 50.0         & 46.0          & 5.98            & 48.6         & 42.0          & 63.3           &      -                 \\
ETPNav~\cite{an2023etpnav}            &                      & \checkmark           & \checkmark           & 4.71            & 65.0         & 57.0         & 49.0          & 5.64            & 54.7         & 44.8          & 61.9           &   -                    \\ \hline
Seq2Seq~\cite{krantz2020beyond}       & \checkmark           &                      &                      & 7.77            & 37.0         & 25.0         & 22.0          & 12.10           & 13.9         & 11.9          & 30.8           &   -                     \\
LAW~\cite{raychaudhuri2021law}        & \checkmark           &                      & \checkmark           & 6.83            & 44.0         & 35.0         & 31.0          & 10.90           & 8.0          & 8.0           & 38.0           &    -                    \\
CM2~\cite{georgakis2022cross}         & \checkmark           &                      & \checkmark           & 7.02            & 41.0         & 34.0         & 27.0          & -               & -            & -             & -              &    -                    \\
WS-MGMap~\cite{chen2022weakly}        & \checkmark           &                      & \checkmark           & 6.28            & 47.0         & 38.0         & 34.0          & -               & -            & -             & -              &     -                   \\
ETPNav+FF~\cite{wang2024sim}          & \checkmark           &                      & \checkmark           & 5.95            & 55.8         & 44.9         & 30.4          & 8.79            & 25.5         & 18.1          & -              &   -                     \\
AO-Planner~\cite{chen2024affordances} &                      & \checkmark           &                      & 5.55            & 59.0         & 47.0         & 33.0          & 7.06            & 43.3         & 30.5          & 50.1           &                       \\ \hline
NaVid-7B~\cite{zhang2024navid}           & \checkmark           &                      &                      & 5.47            & 49.0         & 37.0         & 35.0          & -               & -            & -             & -              &   -                     \\
Uni-NaVid-7B*~\cite{zhang2024uninavid}   & \checkmark           &                      &                      & 5.58            & 53.3         & 47.0         & 42.7          & 6.24            & 48.7         & 40.9          & -              &     -                \\
NaVILA-7B*~\cite{cheng2024navila}        & \checkmark           &                      &                      & 5.22            & 62.5         & 54.0         & 49.0          & 6.77            & 49.3         & 44.0          & 58.8           &     -                 \\
StreamVLN-7B~\cite{streamvln}            & \checkmark           &                      &                      & 5.43            & 62.5         & 52.8         & 47.2          & 6.72            & 48.6         & 42.5          & 60.2           & 19G                   \\
DecoVLN-7B*~\cite{cvpr2026decovln}                            & \checkmark           & \multicolumn{1}{l}{} & \multicolumn{1}{l}{} & 5.01            & 63.5         & 56.3         & 50.5          & 5.73            & 54.2         & 46.3          & 63.5           & 17G                   \\
DualVLN-7B*~\cite{dualvln}                            & \checkmark           & \multicolumn{1}{l}{} & \multicolumn{1}{l}{} & 4.05            & 70.7         & 64.3         & 58.5          & 4.58            & 61.4         & 51.8          & 70.0           & 18G                   \\
InternVLA-N1-8.3B*~\cite{internvla-n1}                     & \checkmark           & \multicolumn{1}{l}{} & \multicolumn{1}{l}{} & 4.02            & 71.2         & 65.1         & 59.3          & 5.91            & 53.5         & 46.1          & 65.3           & 21G                   \\
AgentVLN-3B*~\cite{xin2026agentvln}                           & \checkmark           & \multicolumn{1}{l}{} & \multicolumn{1}{l}{} & 3.88            & 73.5         & 67.2         & 64.7          & 3.92            & 69.5         & 61.3          & 74.6           & 11G                   \\

PanoVLN-5B~\cite{panovln}
& & \checkmark &
& 3.10 & 79.7 & 73.9 & 67.9
& \textbf{3.14} & 74.1 & 63.9 & 71.4
& 12G \\

OrbitVLN-0.8B
& & \checkmark &
& 4.56 & 69.8 & 63.6 & 55.9
& 4.50 & 64.9 & 54.3 & 67.1
& \textbf{2.4G} \\

OrbitVLN-2B
& & \checkmark &
& 3.23 & 77.9 & 71.8 & 66.2
& 3.71 & 71.5 & 60.8 & 71.9
& 5.1G \\

\rowcolor[HTML]{EAFFFE}
OrbitVLN-4B
& & \checkmark &
& \textbf{2.89}
& \textbf{81.2}
& \textbf{76.1}
& \textbf{70.6}
& 3.20
& \textbf{75.6}
& \textbf{65.9}
& \textbf{75.5}
& 10G \\ \hline

\end{tabular}
}
\vspace{0.15cm}
\caption{
% Comparison results with SOTA methods on the Val-Unseen dataset for R2R-CE and RxR-CE. By default, all methods are trained without navigation data beyond R2R-CE and RxR-CE. 
Comparison with state-of-the-art methods on the Val-Unseen splits of R2R-CE and RxR-CE. By default, all methods are trained exclusively on navigation data from R2R-CE and RxR-CE.
* indicates training with additional large-scale datasets. Our method outperforms all approaches on the same benchmarks, even surpassing certain VLN models that were trained with additional large-scale datasets.}
\label{tab:main_results}
\vspace{-0.1cm}
\end{table}

\subsection{Implementation Details}
Our models are initialized from Qwen3.5-4B, 2B and 0.8B. During training, we freeze the visual encoder and multimodal projection modules while fully fine-tuning the language model. We use the AdamW optimizer with a batch size of 128 and a peak learning rate of $2 \times 10^{-5}$ for the language model. A warmup ratio of 0.03 is employed to ensure training stability during the initial stage. All models are trained using BF16 precision. Historical observations are arranged in chronological order, with each context containing up to eight uniformly sampled frames at a resolution of $512 \times 256$. During training, the ERP panoramas are maintained at a resolution of $1024 \times 512$. Forward-facing crops are directly sampled from the native ERP panoramas according to rectangular angular regions, with horizontal wrap-around supported. No perspective reprojection is performed. Further implementation details are provided in the supplementary material.

\subsection{Navigation Experiments}

We first evaluate OrbitVLN against SOTA methods on the R2R-CE and RxR-CE Val-Unseen benchmarks. The baselines include waypoint prediction models that leverage multi-sensor inputs and large VLN models. The results are presented in ~\cref{tab:main_results}. OrbitVLN is available in three model sizes: 0.8B, 2B, and 4B, all of which support deployment on low-power edge devices. Notably, the smallest variant, OrbitVLN-0.8B, requires only 2.4 GB of peak GPU memory while outperforming most existing VLN models, making it the first 0.8B-parameter model for VLN navigation. OrbitVLN-2B achieves a favorable balance between computational cost and navigation performance, delivering results comparable to current SOTA methods. OrbitVLN-4B further surpasses SOTA methods on most evaluation metrics, achieving SRs of 76.1 and 75.6 on R2R-CE and RxR-CE, respectively, with a peak GPU memory consumption of only 10 GB. These results demonstrate that OrbitVLN enables high-performance panoramic vision-and-language navigation with relatively modest computational resources, providing a scalable family of models for on-device robotic deployment across different hardware configurations.

\begin{figure*}[]
  \centering
   \includegraphics[width=1.0\linewidth]{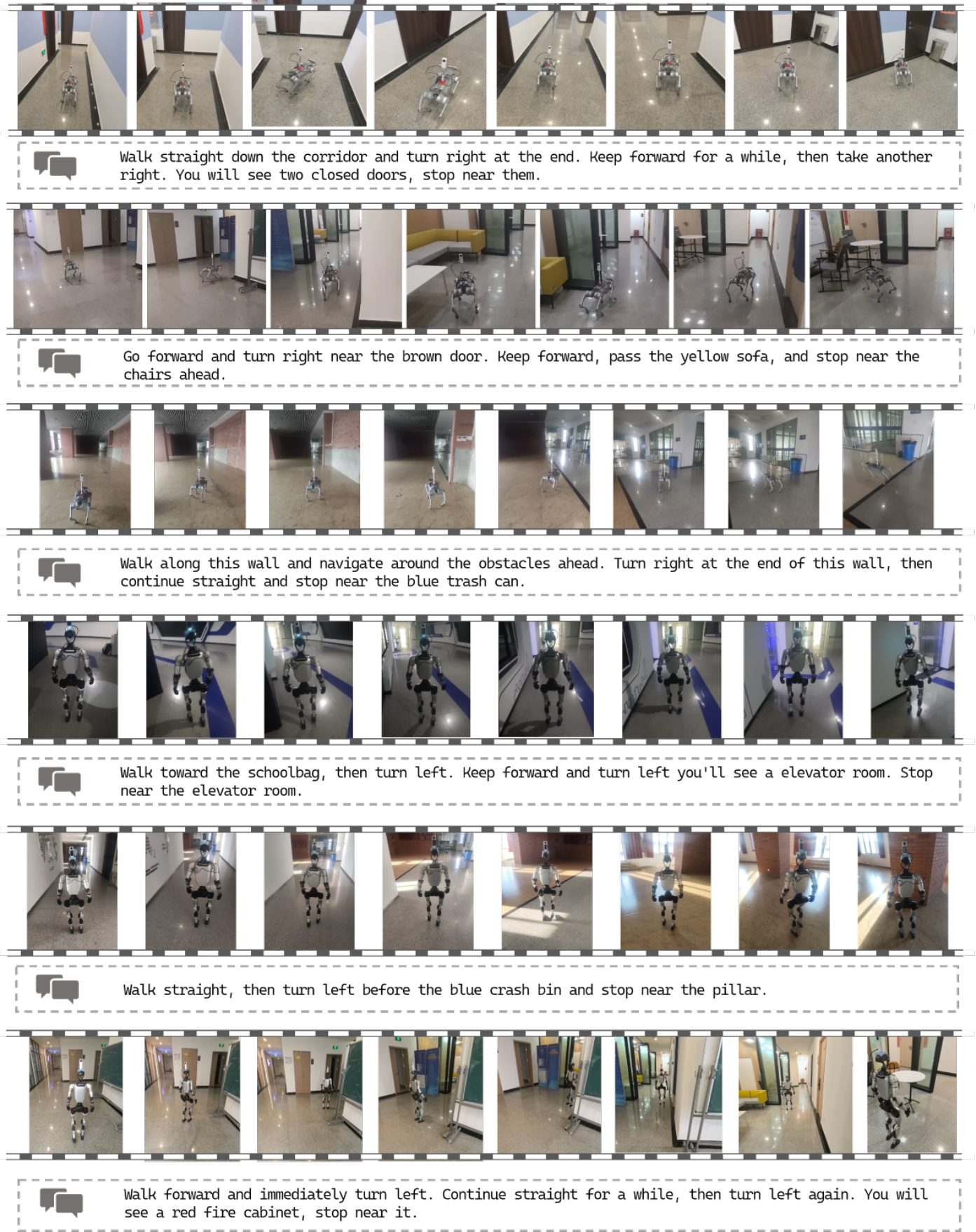}
   \caption{Real-world deployment of OrbitVLN on Unitree Go2 and G1 robots.}
   \label{fig:real}
   %\vspace{-0.5cm}
\end{figure*}
%\vspace{-0.25cm}

\subsection{Real-World Deployment}
Most existing VLN models rely on remote servers for inference, whereas all three OrbitVLN variants support efficient on-device inference. This allows the model size to be flexibly selected according to hardware capabilities and the desired decision frequency. Furthermore, by decoupling high-level navigation reasoning from low-level sensor processing and robot motion execution, OrbitVLN accommodates diverse sensor configurations and robotic platforms through interchangeable perception and control skills. In our real-world experiments, we use an Insta360 X5 panoramic camera as the visual sensing device and an NVIDIA Jetson Orin as the onboard computing platform. We evaluate the navigation performance on both quadrupedal and humanoid robot platforms. The experimental results are illustrated in ~\cref{fig:real}. Further implementation and deployment details are provided in the supplementary material.

\subsection{Ablation Study}
\begin{wraptable}{r}{0.6\linewidth}
\vspace{-0.2cm}
\centering
\scriptsize
\setlength{\tabcolsep}{2pt}
\begin{tabular*}{\linewidth}
{@{\extracolsep{\fill}}ccccccc@{}}
\hline
SO & ERP & APQ & NE $\downarrow$ & SR $\uparrow$ 
   & SPL $\uparrow$ & Latency $\downarrow$ \\
\hline
           &            &            & 7.62 & 46.2 & 39.7 & 32s \\
\checkmark &            &            & 4.16 & 67.2 & 58.3 & \textbf{31s} \\
\checkmark & \checkmark &            & 3.25 & 73.9 & 63.5 & 55s \\
\checkmark & \checkmark & \checkmark & \textbf{3.20} & \textbf{75.6} & \textbf{65.9} & 39s \\
\hline
\end{tabular*}
\vspace{1mm}
\caption{Ablation study of different modules in RxR-CE.
SO denotes the Skill-Orchestrated mechanism.}
\label{tab:ablation}
\vspace{-0.4cm}
\end{wraptable}
We conduct systematic ablation studies on the RxR-CE Val-Unseen dataset to investigate the contributions of individual components to navigation performance as shown in ~\cref{tab:ablation}. Under the baseline configuration without any of the proposed components, the model achieves an SR of only 46.2\%. Introducing the Skill-Orchestrated Panoramic Navigation framework leads to a substantial improvement in navigation performance. Although incorporating ERP panoramic observations further improves navigation performance, its increased computational cost also results in higher inference latency. In contrast, the APQ mechanism not only reduces inference latency but also further improves navigation performance by mitigating directional ambiguity caused by irrelevant visual cues. These results validate the effectiveness of the proposed components and demonstrate that OrbitVLN achieves a favorable balance between navigation performance and inference efficiency.

% \begin{table}[t]
% \centering
% \begin{tabular*}{\linewidth}{@{\extracolsep{\fill}}ccccccc@{}}
% \hline
% SO & ERP & APQ & NE $\downarrow$ & SR $\uparrow$ & SPL $\uparrow$ & Latency \\ 
% \hline
%            &            &            & 7.62 & 46.2 & 39.7 & 32s \\
% \checkmark &            &            & 4.16 & 67.2 & 58.3 & 31s \\
% \checkmark & \checkmark &            & 3.25 & 73.9 & 63.5 & 55s \\
% \checkmark & \checkmark & \checkmark & 3.20 & 75.6 & 65.9 & 39s \\ 
% \hline
% \end{tabular*}
% \caption{Ablation study of different modules in RxR-CE. 
% SO denotes the Skill-Orchestrated mechanism.}
% \label{tab:ablation}
% \vspace{-0.3cm}
% \end{table}

\begin{wrapfigure}{R}{0.50\textwidth}
    \centering
    \vspace{-0.3cm}
    \includegraphics[width=\linewidth]{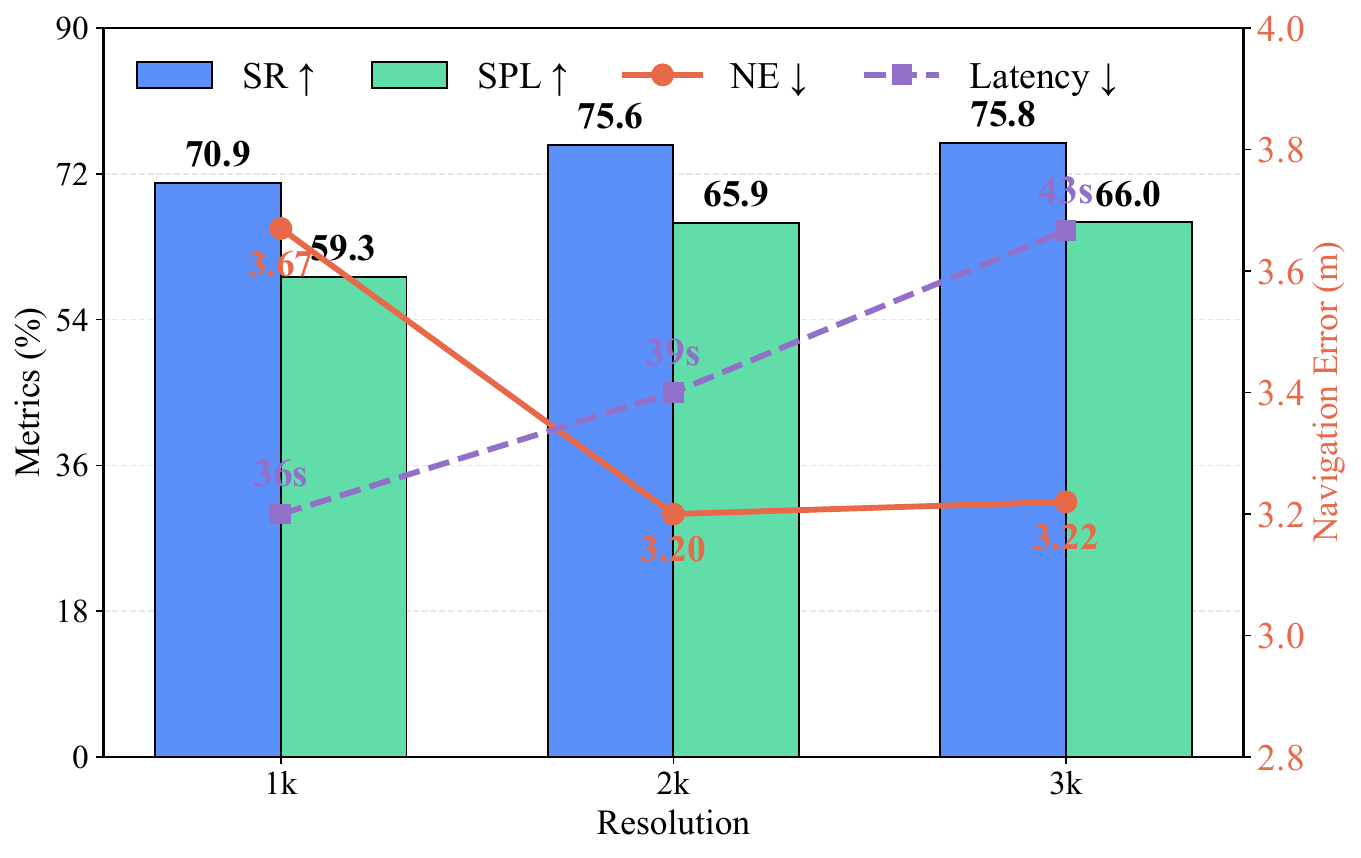}
    \caption{Ablation study of different ERP resolutions.}
    \label{fig:abla_resolution}
    \vspace{-0.3cm}
\end{wrapfigure}

\textbf{Adaptive Panorama Querying.} To further validate the effectiveness of the APQ mechanism, we compare it against panoramic observation strategies with different fixed panoramic-query rates as shown in ~\cref{tab:ablation}. The results show that navigation performance generally improves as the frequency of panoramic queries increases, indicating that additional panoramic observations help recover navigational cues beyond the forward-facing field of view. However, this improvement comes at the cost of substantially increased inference overhead. Although panoramic observations provide complete 360-degree circumferential visual information, they also introduce semantic cues from multiple directions. Directly relying on panoramic information at every decision step may expose the model to visual distractions and directional ambiguity caused by cues unrelated to the current navigation objective. In contrast, APQ adopts a Forward-first, Panorama-on-demand strategy, dynamically requesting panoramic observations only when additional circumferential visual evidence is needed, thereby achieving the best navigation performance while effectively controlling inference overhead. Specifically, APQ achieves an NE of 3.20, an SR of 75.6, and an SPL of 65.9, outperforming all fixed-rate panoramic observation strategies across these metrics.

\textbf{ERP Resolution.}
To investigate the impact of ERP resolution on navigation performance and inference efficiency, we conduct comparative experiments using three input resolutions: 1K, 2K, and 3K. The results are reported in ~\cref{fig:abla_resolution}. As shown, increasing the ERP input resolution effectively improves navigation performance. Specifically, increasing the resolution from 1K to 2K reduces NE from 3.67 to 3.20 and improves SR from 70.9 to 75.6. This indicates that low-resolution panoramic images may lose critical visual details, making it difficult for the model to accurately recognize distant landmarks, local spatial structures, and candidate navigation points. Increasing the image resolution appropriately preserves richer spatial and semantic cues, enabling more accurate panoramic spatial understanding and navigation decisions. However, further increasing the resolution to 3K yields diminishing improvements in navigation performance. Considering both navigation performance and inference efficiency, 2K provides a more favorable trade-off between performance and computational overhead. Therefore, we adopt 2K as the default ERP input resolution in all subsequent experiments.

\section{Conclusion}
We presented OrbitVLN, a skill-orchestrated, edge-deployable framework for panoramic vision-and-language navigation. OrbitVLN uses a high-level vision-language model for circular spatial reasoning and delegates sensor processing, geometric goal localization, path planning, and motion control to specialized skills. Adaptive Panorama Querying uses the forward view as a directional reference and requests a panorama from the same robot pose only when additional evidence is needed. On the unseen validation splits of R2R-CE and RxR-CE, OrbitVLN-4B achieves success rates of 76.1\% and 75.6\%, respectively. On RxR-CE, adding APQ improves the success rate from 73.9\% to 75.6\% while reducing inference latency from 55 s to 39 s. Onboard deployments on quadrupedal and humanoid robots further demonstrate the effectiveness of the framework across robotic platforms.

% \section*{Acknowledgments}
% Acknowledge funding, collaborators, and other support, if applicable.

\bibliographystyle{plainnat}
\bibliography{references}

@inproceedings{r2r,
  title={Vision-and-language navigation: Interpreting visually-grounded navigation instructions in real environments},
  author={Anderson, Peter and Wu, Qi and Teney, Damien and Bruce, Jake and Johnson, Mark and S{\"u}nderhauf, Niko and Reid, Ian and Gould, Stephen and Van Den Hengel, Anton},
  booktitle={Proceedings of the IEEE/CVF Conference on Computer Vision and Pattern Recognition},
  year={2018}
}

@inproceedings{rxr,
  title={Room-across-room: Multilingual vision-and-language navigation with dense spatiotemporal grounding},
  author={Ku, Alexander and Anderson, Peter and Patel, Roma and Ie, Eugene and Baldridge, Jason},
  booktitle={Proceedings of the 2020 Conference on Empirical Methods in Natural Language Processing},
  pages={4392--4412},
  year={2020}
}

@inproceedings{krantz2021waypoint,
  title={Waypoint models for instruction-guided navigation in continuous environments},
  author={Krantz, Jacob and Gokaslan, Aaron and Batra, Dhruv and Lee, Stefan and Maksymets, Oleksandr},
  booktitle={Proceedings of the IEEE/CVF International Conference on Computer Vision},
  year={2021}
}

@inproceedings{hong2022bridging,
  title={Bridging the Gap Between Learning in Discrete and Continuous Environments for Vision-and-Language Navigation},
  author={Hong, Yicong and Wang, Zun and Wu, Qi and Gould, Stephen},
  booktitle={Proceedings of the IEEE/CVF Conference on Computer Vision and Pattern Recognition},
  year={2022}
}

@article{an2023etpnav,
  title={ETPNav: Evolving Topological Planning for Vision-Language Navigation in Continuous Environments},
  author={An, Dong and Wang, Hanqing and Wang, Wenguan and Wang, Zun and Huang, Yan and He, Keji and Wang, Liang},
  journal={IEEE Transactions on Pattern Analysis and Machine Intelligence},
  year={2024},
  publisher={IEEE}
}

@inproceedings{raychaudhuri2021law,
  title={Language-aligned waypoint (law) supervision for vision-and-language navigation in continuous environments},
  author={Raychaudhuri, Sonia and Wani, Saim and Patel, Shivansh and Jain, Unnat and Chang, Angel X},
  booktitle={Proceedings of the Conference on Empirical Methods in Natural Language Processing},
  pages={4018--4028},
  year={2021}
}

@inproceedings{georgakis2022cross,
  title={Cross-modal Map Learning for Vision and Language Navigation},
  author={Georgakis, Georgios and Schmeckpeper, Karl and Wanchoo, Karan and Dan, Soham and Miltsakaki, Eleni and Roth, Dan and Daniilidis, Kostas},
  booktitle={Proceedings of the IEEE/CVF Conference on Computer Vision and Pattern Recognition},
  year={2022}
}

@inproceedings{chen2022weakly,
  title={Weakly-supervised multi-granularity map learning for vision-and-language navigation},
  author={Chen, Peihao and Ji, Dongyu and Lin, Kunyang and Zeng, Runhao and Li, Thomas H and Tan, Mingkui and Gan, Chuang},
  booktitle={Advances in Neural Information Processing Systems},
  volume={35},
  pages={27443--27456},
  year={2022}
}

@inproceedings{wang2024sim,
  title={Sim-to-real transfer via 3d feature fields for vision-and-language navigation},
  author={Wang, Zihan and Li, Xiangyang and Yang, Jiahao and Liu, Yeqi and Jiang, Shuqiang},
  booktitle={Conference on Robot Learning},
  pages={2982--2995},
  year={2024}
}

@article{zhang2024navid,
  title={Navid: Video-based vlm plans the next step for vision-and-language navigation},
  author={Zhang, Jiazhao and Wang, Kunyu and Xu, Rongtao and Zhou, Gengze and Hong, Yicong and Fang, Xiaomeng and Wu, Qi and Zhang, Zhizheng and Wang, He},
  journal={Robotics: Science and Systems},
  year={2024}
}

@article{zhang2024uninavid,
  title={Uni-NaVid: A Video-based Vision-Language-Action Model for Unifying Embodied Navigation Tasks},
  author={Zhang, Jiazhao and Wang, Kunyu and Wang, Shaoan and Li, Minghan and Liu, Haoran and Wei, Songlin and Wang, Zhongyuan and Zhang, Zhizheng and Wang, He},
  journal={Robotics: Science and Systems},
  year={2025}
}

@article{cheng2024navila,
  title={Navila: Legged robot vision-language-action model for navigation},
  author={Cheng, An-Chieh and Ji, Yandong and Yang, Zhaojing and Gongye, Zaitian and Zou, Xueyan and Kautz, Jan and B{\i}y{\i}k, Erdem and Yin, Hongxu and Liu, Sifei and Wang, Xiaolong},
  journal={Robotics: Science and Systems},
  year={2025}
}

@article{streamvln,
  title={Streamvln: Streaming vision-and-language navigation via slowfast context modeling},
  author={Wei, Meng and Wan, Chenyang and Yu, Xiqian and Wang, Tai and Yang, Yuqiang and Mao, Xiaohan and Zhu, Chenming and Cai, Wenzhe and Wang, Hanqing and Chen, Yilun and others},
  journal={arXiv preprint arXiv:2507.05240},
  year={2025}
}

@inproceedings{navgpt,
  title={Navgpt: Explicit reasoning in vision-and-language navigation with large language models},
  author={Zhou, Gengze and Hong, Yicong and Wu, Qi},
  booktitle={Proceedings of the AAAI Conference on Artificial Intelligence},
  volume={38},
  number={7},
  pages={7641--7649},
  year={2024}
}

@inproceedings{an20221st,
  title={1st place solutions for rxr-habitat vision-and-language navigation competition},
  author={An, Dong and Wang, Zun and Li, Yangguang and Wang, Yi and Hong, Yicong and Huang, Yan and Wang, Liang and Shao, Jing},
  booktitle=CVPRW,
  year={2022}
}

@inproceedings{krantz2020beyond,
  title={Beyond the Nav-Graph: Vision and Language Navigation in Continuous Environments},
  author={Jacob Krantz and Erik Wijmans and Arjun Majundar and Dhruv Batra and Stefan Lee},
  booktitle=ECCV,
  year={2020}
 }

@article{chen2024affordances,
  title={Affordances-Oriented Planning using Foundation Models for Continuous Vision-Language Navigation},
  author={Chen, Jiaqi and Lin, Bingqian and Liu, Xinmin and Liang, Xiaodan and Wong, Kwan-Yee K},
  journal={arXiv preprint},
  year={2024}
}

@article{qwen3_vl,
  title={Qwen3-vl technical report},
  author={Bai, Shuai and Cai, Yuxuan and Chen, Ruizhe and Chen, Keqin and Chen, Xionghui and Cheng, Zesen and Deng, Lianghao and Ding, Wei and Gao, Chang and Ge, Chunjiang and others},
  journal={arXiv preprint arXiv:2511.21631},
  year={2025}
}

@article{navfom,
  title={Embodied navigation foundation model},
  author={Zhang, Jiazhao and Li, Anqi and Qi, Yunpeng and Li, Minghan and Liu, Jiahang and Wang, Shaoan and Liu, Haoran and Zhou, Gengze and Wu, Yuze and Li, Xingxing and others},
  journal={arXiv preprint arXiv:2509.12129},
  year={2025}
}

@article{janusvln,
  title={Janusvln: Decoupling semantics and spatiality with dual implicit memory for vision-language navigation},
  author={Zeng, Shuang and Qi, Dekang and Chang, Xinyuan and Xiong, Feng and Xie, Shichao and Wu, Xiaolong and Liang, Shiyi and Xu, Mu and Wei, Xing},
  journal={arXiv preprint arXiv:2509.22548},
  year={2025}
}

@misc{internvla-n1,
    title = {{InternVLA-N1: An} Open Dual-System Navigation Foundation Model with Learned Latent Plans},
    author = {InternNav Team},
    year = {2025},
    booktitle={arXiv},
}

@inproceedings{dualvln,
      title={Ground Slow, Move Fast: A Dual-System Foundation Model for Generalizable Vision-and-Language Navigation},
      author={Wei, Meng and Wan, Chenyang and Peng, Jiaqi and Yu, Xiqian and Yang, Yuqiang and Feng, Delin and Cai, Wenzhe and Zhu, Chenming and Wang, Tai and Pang, Jiangmiao and Liu, Xihui},
      booktitle={International Conference on Learning Representations},
      year={2026}
}

@article{efficientvln,
  title={Efficient-VLN: A Training-Efficient Vision-Language Navigation Model},
  author={Zheng, Duo and Huang, Shijia and Li, Yanyang and Wang, Liwei},
  journal={arXiv preprint arXiv:2512.10310},
  year={2025}
}

@misc{qwen35,
    title  = {{Qwen3.5}: Towards Native Multimodal Agents},
    author = {{Qwen Team}},
    month  = {February},
    year   = {2026},
    url    = {https://qwen.ai/blog?id=qwen3.5}
}

@article{yuan2025pixelrefer,
  title={Pixelrefer: A unified framework for spatio-temporal object referring with arbitrary granularity},
  author={Yuan, Yuqian and Zhang, Wenqiao and Li, Xin and Wang, Shihao and Li, Kehan and Li, Wentong and Xiao, Jun and Zhang, Lei and Ooi, Beng Chin},
  journal={arXiv preprint arXiv:2510.23603},
  year={2025}
}

@article{cvpr2026decovln,
  title={DecoVLN: Decoupling Observation, Reasoning, and Correction for Vision-and-Language Navigation},
  author={Xin, Zihao and Li, Wentong and Jiang, Yixuan and Wang, Bin and Cong, Runmin and Qin, Jie and Huang, Shengjun},
  journal={arXiv preprint arXiv:2603.13133},
  year={2026}
}

@article{xin2026agentvln,
  title={AgentVLN: Towards Agentic Vision-and-Language Navigation},
  author={Xin, Zihao and Li, Wentong and Jiang, Yixuan and Huang, Ziyuan and Wang, Bin and Li, Piji and Zhu, Jianke and Qin, Jie and Huang, Shengjun},
  journal={arXiv preprint arXiv:2603.17670},
  year={2026}
}

@inproceedings{idealvln,
  title={Instruction Decomposition and Action Alignment for Vision-Language Navigation},
  author={Xin, Zihao and Li, Wentong and Jiang, Yixuan and Wang, Bin and Li, Piji and Zhu, Jianke and Qin, Jie and Huang, Sheng-Jun},
  booktitle={Forty-third International Conference on Machine Learning}
}

@inproceedings{won2020omnislam,
  author    = {Won, Changhee and Seok, Hochang and Cui, Zhaopeng and Pollefeys, Marc and Lim, Jongwoo},
  title     = {{OmniSLAM}: Omnidirectional Localization and Dense Mapping for Wide-baseline Multi-camera Systems},
  booktitle = {2020 IEEE International Conference on Robotics and Automation (ICRA)},
  year      = {2020},
  pages     = {559--566}
}

@inproceedings{xie2024omnidirectional,
  author    = {Xie, Weijian and Chu, Guanyi and Qian, Quanhao and Yu, Yihao and Zhai, Shangjin and Chen, Danpeng and Wang, Nan and Bao, Hujun and Zhang, Guofeng},
  title     = {Omnidirectional Dense {SLAM} for Back-to-back Fisheye Cameras},
  booktitle = {2024 IEEE International Conference on Robotics and Automation (ICRA)},
  year      = {2024},
  pages     = {1653--1660}
}

@inproceedings{fried2018speaker,
  author    = {Fried, Daniel and Hu, Ronghang and Cirik, Volkan and Rohrbach, Anna and Andreas, Jacob and Morency, Louis-Philippe and Berg-Kirkpatrick, Taylor and Saenko, Kate and Klein, Dan and Darrell, Trevor},
  title     = {Speaker-Follower Models for Vision-and-Language Navigation},
  booktitle = {Advances in Neural Information Processing Systems},
  volume    = {31},
  year      = {2018}
}

@article{panovln,
  author  = {Wang, Zhen and Wang, Changpeng and Liu, Zhe and Qi, Zhangyang and Lu, Yuxiang and Zeng, Zimo and Qi, Donglian and Chen, Xi},
  title   = {{PanoVLN}: Towards Effective Panoramic Vision-and-Language Navigation},
  journal = {arXiv preprint arXiv:2609.34759},
  year    = {2026}
}

@article{zhang2026supernav,
  title={Supernav: An agentic navigation system for any task in any scene},
  author={Zhang, Jinkai and Xu, Jingyi and Yu, Yuanhong and Guo, Jiarui and Hu, Ruizhen and Bao, Hujun and Zhou, Xiaowei and Peng, Sida},
  journal={arXiv preprint arXiv:2610.12126},
  year={2026}
}

@article{wang2026scoutnav,
  title={ScoutNav: Look-Act Decoupling for Cost-Efficient Agentic Vision-and-Language Navigation},
  author={Wang, Bin and Xin, Zihao and Chen, Tuo and Luo, Weihao and Hu, Lianyu and Cong, Runmin and Li, Wentong and Zhang, Wei and Jiang, Xudong},
  journal={arXiv preprint arXiv:2611.41535},
  year={2026}
}

@article{li2026agenticnav,
  title={AgenticNav: Zero-Shot Vision-and-Language Navigation as a Tool-Calling Harness},
  author={Li, Yijian and Li, Changze and Shi, Hantian and Luo, Jiaying and Cai, Jiyuan and Yang, Ming and Qin, Tong},
  journal={arXiv preprint arXiv:2606.10577},
  year={2026}
}

@article{chen2026harnessvln,
  title={Harnessvln: Unifying training-free embodied navigation through an agent harness},
  author={Chen, Yang and Che, Lirong and Huang, Zhenyu and Fu, Wenbo and Wang, Chuang and Cao, Xu and Liu, Daqi and Yang, Yuzhe and Su, Jian and Guo, Lan-Zhe},
  journal={arXiv preprint arXiv:2609.15195},
  year={2026}
}

@article{jiang2026geoscaffold,
  title={GeoScaffold: Learning Compact Geometric Latents via Reconstruction for Efficient Vision-Language Navigation},
  author={Jiang, Yixuan and Li, Wentong and Liu, An and Xin, Zihao and Tang, Fulin and Leng, Cong and Gao, Yang and Cheng, Jian},
  journal={arXiv preprint arXiv:2610.02697},
  year={2026}
}

@article{liu2026span,
  title={SPAN-Nav: Generalized Spatial Awareness for Versatile Vision-Language Navigation},
  author={Liu, Jiahang and Xu, Tianyu and Chen, Jiawei and Yue, Lu and Zhang, Jiazhao and Wang, Zhiyong and Li, Minghan and Zhao, Qisheng and Li, Anqi and Su, Qi and others},
  journal={arXiv preprint arXiv:2603.09163},
  year={2026}
}

@article{guo2026awarevln,
  title={AwareVLN: Reasoning with Self-awareness for Vision-Language Navigation},
  author={Guo, Wenxuan and Xu, Xiuwei and Liu, Yichen and Li, Xiangyu and Yin, Hang and Chen, Huangxing and Zheng, Wenzhao and Feng, Jianjiang and Zhou, Jie and Lu, Jiwen},
  journal={arXiv preprint arXiv:2605.22816},
  year={2026}
}

@article{li2026sparsity,
  title={Sparsity-Adaptive Mixture-of-Depth for Efficient Vision-Language Models},
  author={Li, Bairui and Wei, Xinyu and Liu, Xuyang and Zhang, Jinrui and Qi, Zhiyuan and Wang, Zeqing and Li, Wentong and Zhang, Lei},
  journal={arXiv preprint arXiv:2611.36226},
  year={2026}
}

@misc{scoutnav,
      title={ScoutNav: Look-Act Decoupling for Cost-Efficient Agentic Vision-and-Language Navigation}, 
      author={Bin Wang and Zihao Xin and Tuo Chen and Weihao Luo and Lianyu Hu and Runmin Cong and Wentong Li and Wei Zhang and Xudong Jiang},
      year={2026},
      eprint={2611.41535},
      archivePrefix={arXiv},
      primaryClass={cs.RO},
      url={https://arxiv.org/abs/2611.41535}, 
}

@misc{scaffoldnav,
      title={ScaffoldNav: Geometric Scaffolding for Efficient Vision-Language Navigation}, 
      author={Yixuan Jiang and Wentong Li and An Liu and Zihao Xin and Fulin Tang and Cong Leng and Yang Gao and Jian Cheng},
      year={2026},
      eprint={2610.02697},
      archivePrefix={arXiv},
      primaryClass={cs.RO},
      url={https://arxiv.org/abs/2610.02697}, 
}

@misc{bevbert,
      title={BEVBert: Multimodal Map Pre-training for Language-guided Navigation}, 
      author={Dong An and Yuankai Qi and Yangguang Li and Yan Huang and Liang Wang and Tieniu Tan and Jing Shao},
      year={2023},
      eprint={2212.04385},
      archivePrefix={arXiv},
      primaryClass={cs.CV},
      url={https://arxiv.org/abs/2212.04385}, 
}

\clearpage

% ========================== Appendix ============================
\setcounter{section}{0}
\setcounter{table}{0}
\setcounter{equation}{0}
\setcounter{figure}{0}
\setcounter{footnote}{0}

\renewcommand{\thefootnote}{\arabic{footnote}}
\renewcommand\thesection{\Alph{section}}
\renewcommand\thefigure{S\arabic{figure}}
\renewcommand\thetable{S\arabic{table}}

\section*{Appendix}

\section{Panoramic VLN}
Field of View (FOV) determines what environmental information an agent can directly verify at each decision step, and also shapes the coupling between perception and locomotion. An agent with a limited FOV must incrementally change its viewing direction to associate local evidence gathered at different timestamps. Panoramic observation, by contrast, allows the agent to acquire complete omnidirectional visual information from the same pose, providing richer immediate evidence for landmark recognition, path comparison, and direction selection. Translating this perceptual advantage into reliable and efficient navigation requires simultaneously addressing the coordination among computational budget, omnidirectional semantic understanding, and spatial execution.

Natural language instructions typically describe routes through landmarks and their relative relations while omitting exact distances, turning angles, and action-triggering locations. For example, “After passing the desk, turn left into the stairwell'' requires the agent not only to recognize the desk and the stairwell, but also to determine whether “passing'' has been completed and where the left turn should occur. A single landmark may also correspond to multiple consecutive actions, and similar doorways or corridors may correspond to different instruction stages. Consequently, the agent must integrate environmental evidence with trajectory history to determine the concrete meaning of the linguistic description at its current location. A limited field of view further increases uncertainty in this grounding\cite{streamvln, cvpr2026decovln, xin2026agentvln}. Multiple landmarks mentioned in the same instruction may lie in different directions and cannot enter the forward view simultaneously. When the desk already appears in view while the stairwell entrance lies to the side or rear, the current image can support only a partial interpretation of the instruction. The model must determine whether relevant landmarks have already been passed, lie outside the current field of view, or require changing the viewing direction for further verification. During this process, landmark search and instruction execution interact: turning prematurely may cause the agent to deviate from the task path, whereas continuing forward may cause it to miss the correct entrance.

\begin{wrapfigure}{R}{0.60\textwidth}
  \centering
   \includegraphics[width=1.0\linewidth]{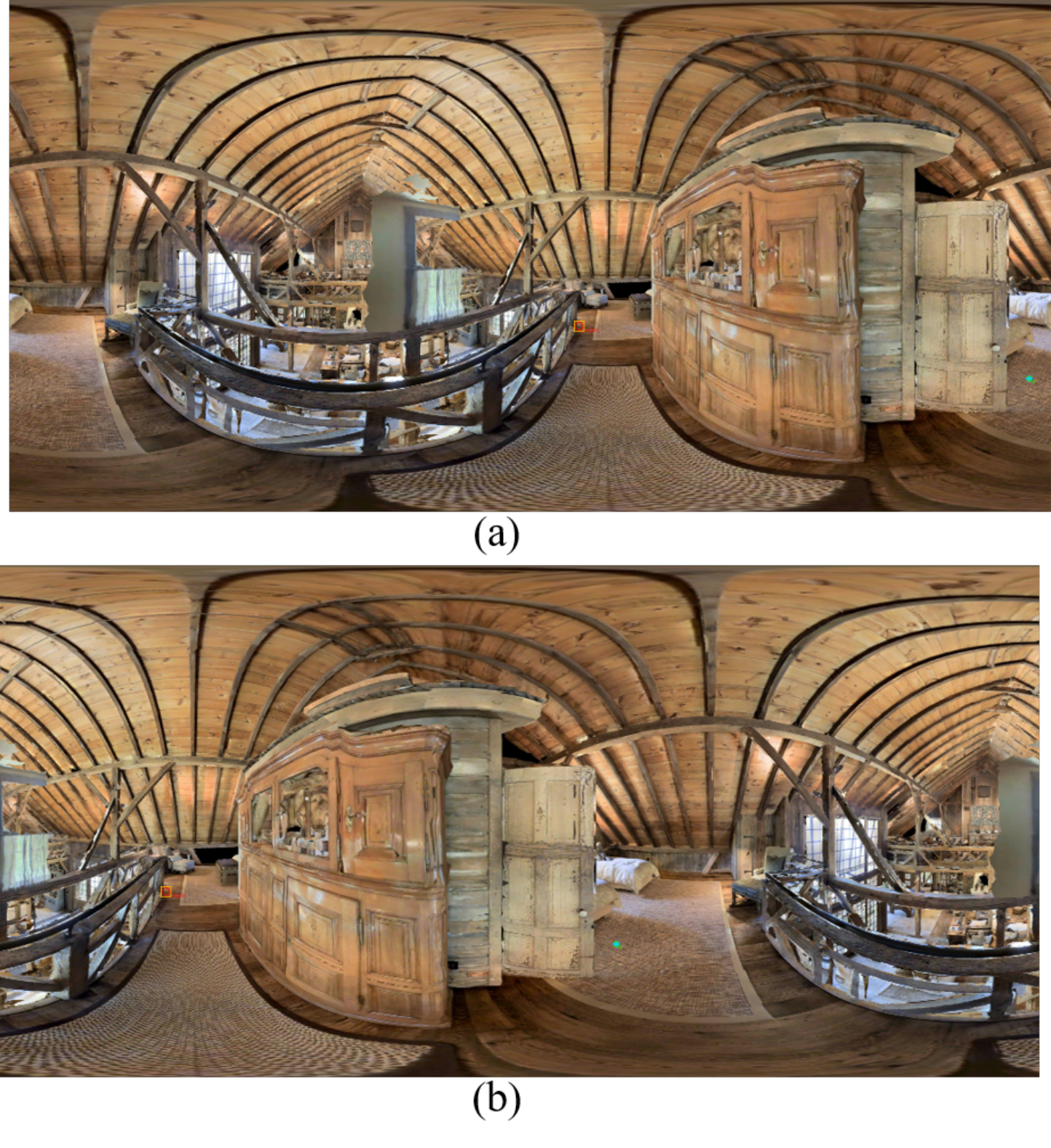}
   \vspace{-4mm}
   \caption{Comparison of different ERP mapping methods under the same scene and different positions. When VLMs cannot effectively understand ERP images and are prone to disorientation, it increases the risk of missing key evidence and making spatial association errors.}
   \label{fig:erp}
   \vspace{-3mm}
\end{wrapfigure}

Let the robot state be $\mathbf{x}_t = (\mathbf{p}_t, \mathbf{R}^{\mathrm{body}}_t)$, where $\mathbf{p}_t$ and $\mathbf{R}^{\mathrm{body}}_t$ denote the position and body orientation, respectively. Given an instruction $L$, visual observation history $o_{0:t}$, and action history $a_{0:t-1}$, the navigation policy and environment interaction process can be written as
\begin{equation}
    \begin{aligned} a_t &\sim \pi\!\left(\cdot\mid L,o_{0:t},a_{0:t-1}\right),\\ \mathbf{x}_{t+1} &= f(\mathbf{x}_t,a_t),\\ o_t^{\mathrm{mono}} &= g(\mathcal{E},\mathbf{x}_t;\Omega_\alpha),\\ o_t^{\mathrm{pano}} &= g(\mathcal{E},\mathbf{x}_t;\Omega_{2\pi}), \qquad \Omega_\alpha\subset\Omega_{2\pi}, \end{aligned}
\end{equation}
% \begin{equation}
%     \begin{aligned}
%         a_t &\sim \pi\!\left(
%             \cdot \mid L,o_{0:t},a_{0:t-1}
%         \right),\\
%         \mathbf{x}_{t+1} &= f(\mathbf{x}_t,a_t),\\[3pt]
%         o_t^{\mathrm{mono}} &=
%             g(\mathcal{E},\mathbf{x}_t;\Omega_\alpha),\\
%         o_t^{\mathrm{pano}} &=
%             g(\mathcal{E},\mathbf{x}_t;\Omega_{2\pi}),\\
%         &\quad \Omega_\alpha \subset \Omega_{2\pi}.
%     \end{aligned}
% \end{equation}
% \begin{equation}
%     \begin{center} a_t \sim \pi\!\left(\cdot\mid L,o_{0:t},a_{0:t-1}\right),\\ \mathbf{x}_{t+1} = f(\mathbf{x}_t,a_t),\\ o_t^{\mathrm{mono}} = g(\mathcal{E},\mathbf{x}_t;\Omega_\alpha),\\ o_t^{\mathrm{pano}} = g(\mathcal{E},\mathbf{x}_t;\Omega_{2\pi}), \qquad \Omega_\alpha\subset\Omega_{2\pi}, \end{center}
% \end{equation}
where $\mathcal{E}$ denotes the environment, $\Omega_\alpha$ denotes the forward field of view with horizontal coverage angle $\alpha$, $\Omega_{2\pi}$ denotes the full omnidirectional field of view, and $g$ incorporates the effect of environmental occlusion on imaging. When a navigation cue is visible from the current pose but its direction lies within $\Omega_{2\pi}\setminus\Omega_\alpha$, a limited-FOV agent that changes its viewing direction via body rotation must execute additional actions to bring that cue into subsequent observations. Thus, the policy's output actions simultaneously serve both path progression and visual search, requiring the model to judge which function should take priority at the current step.

This coupling imposes high demands on historical spatial reasoning. After acquiring images from different directions through continuous rotation, the agent must update its directional reference using action history and associate previously seen landmarks with its current body orientation. If observations also involve translation, the model must further determine whether changes in appearance and relative position stem from ego-motion. As trajectories lengthen, retaining visual evidence, tracking instruction progress, and updating spatial relations jointly compete for context capacity and computational budget. For lightweight models with constrained capacity and historical representations, these demands increase the risk of losing key evidence and making spatial association errors, which can shift the observation distribution through subsequent motion and cause local errors to accumulate over time.

Panoramic observation not only expands the range of visual evidence directly available at a single pose, but also improves the ability to verify missing evidence. When a landmark does not appear in the forward view, the agent can use omnidirectional observations to check whether it lies to the side or behind, thereby reducing the risk of making directional decisions based solely on a local view. In this paper, we refer to the process of jointly analyzing landmarks, spatial structure, and traversable directions across different azimuths—by integrating instructions, trajectory history, and body orientation as circular spatial reasoning.

However, we find that existing VLN methods\cite{dualvln, efficientvln, idealvln, xin2026agentvln} are largely unsuited to panoramic tasks. Direct input of equirectangular projection (ERP) images introduces spherical projection distortion as shown in ~\cref{fig:erp}, horizontal periodicity, and new azimuth conventions, whereas multi-view inputs require the model to associate targets across images and maintain a consistent orientation reference. With a wider field of view, the model may simultaneously observe multiple similar doors, corridors, and stairs, as well as landmarks that have already been passed or should only be reached later. Different regions may match certain words in the instruction, yet only part of the evidence is relevant to action selection at the current stage. The model must therefore jointly judge target identity, spatial relations, and action timing. For instructions containing repeated landmarks, long-horizon dependencies, or elliptical phrasing, selecting a view or target based solely on local semantic similarity is insufficient to reliably determine the next direction. Richer omnidirectional evidence also creates more opportunities for spurious associations, where a model may pair target attributes from one direction with a traversable region from another, resulting in decisions that lack a coherent spatial basis.

\section{Implementation Details}

\begin{wrapfigure}{r}{0.50\textwidth}
  \centering
   \includegraphics[width=1.0\linewidth]{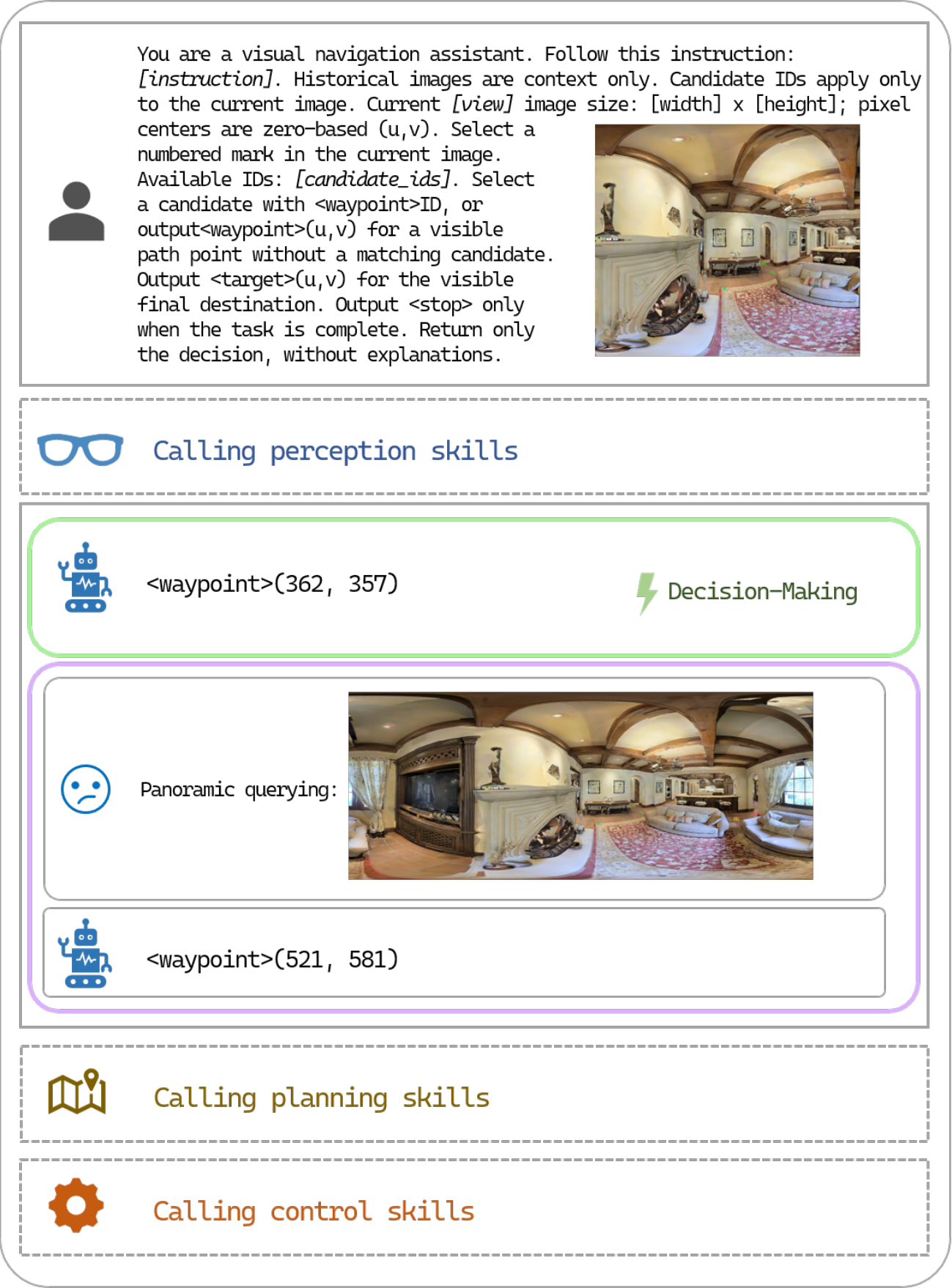}
   \caption{The flowchat and prompts of OrbitVLN.}
   \label{fig:detail}
   \vspace{-4mm}
\end{wrapfigure}

OrbitVLN separates high-level semantic decision-making from low-level environment interaction. The prompts and flowchart of OrbitVLN are shown in ~\cref{fig:detail} . The perception skill unifies input signals of various formats into ERP panoramic inputs, and computes candidate sets along with available geometric correspondences. Based on the instruction, history, and current decision map, the vision-language model (VLM) selects a local goal or requests supplementary observations. The planning skill converts a valid goal into a path, and the control skill executes a bounded path segment and returns the updated robot state. The model does not directly predict chassis velocities or joint commands. During training, the current full ERP input is $1024\times512$, whereas during default inference it is $2048\times1024$. Historical images are standardized to $512\times256$, up to a maximum of eight frames arranged in chronological order. Historical frames are sampled uniformly from the complete observation history prior to the current frame; neither the current nor future frames are included in the history, and historical ground-truth/expert answers are not used as visual history inputs. Extra consecutive recent frames are disabled by default.

% \begin{figure*}[t]
%   \centering
%    \includegraphics[width=1.0\linewidth]{app_imgs/real_sum.pdf}
%    \caption{We conducted navigation experiments on \textit{\textbf{quadruped}} and \textbf{\textit{humanoid}} robots across diverse scenarios, including challenging environments such as glare and low light. Experimental results demonstrate that OrbitVLN exhibits strong robustness across various scenarios and can transfer across multiple robotic platforms.   }
%    \label{fig:real_sum}
% \end{figure*}

The forward view is cropped directly as a rectangular angular region from the raw ERP, with horizontal and vertical spans of $110^\circ$ and $90^\circ$, respectively, supporting horizontal wrap-around without perspective reprojection. Letting the cropping source image size be $W_0\times H_0$, the crop width and height are obtained by rounding $W_0(110/360)$ and $H_0(90/180)$, with the center determined by the relative rotation from the camera to the body. When no extra output size is configured, the cropped pixel dimensions are preserved. Therefore, the input resolution of the full panorama is not automatically equal to the cropping source resolution. The complete prompt is shown in the figure.

\section{Efficient APQ}
In our experiments, we observe that after introducing the APQ mechanism, the panoramic semantic supplementation rate in general scenarios is roughly 30\%, meaning that compared with panoramic decision-making, OrbitVLN with APQ reduces computational cost by approximately 60\%. It also substantially suppresses cross-directional interference caused by redundant semantics. An ERP simultaneously presents landmarks and passages across multiple omnidirectional directions within a single image. For the current decision, part of this information helps distinguish the route, while other parts are irrelevant to the current instruction stage. For example, visually similar doorways or corridors may appear both ahead and behind. Relying solely on local semantic matching, a model may recognize a landmark of the right category while binding it to the wrong spatial direction or route stage.

Such interference leads the model to misbind genuinely visible landmarks spatially, as well as to rely on linguistic priors to hallucinate passages and goal locations when evidence is conflicting or insufficient. The former manifests as directional or referential errors, whereas the latter can produce navigation hallucinations lacking visual support. APQ takes the forward view as the default entry point so that routine decisions first organize evidence around the current heading, local structure, and instruction progress; broader omnidirectional context is introduced only when side or rear information is needed. In this way, the full panorama shifts from a constantly present pool of distractors into an evidence source accessed on demand according to task needs. This mechanism combines local focus with global access: forward input reduces irrelevant semantics directly participating in current judgments, while panoramic queries preserve the ability to recover critical cues outside the field of view. By regulating when evidence enters decision-making, APQ reduces panoramic processing while retaining access to side and rear information, lowering the risk of erroneous semantic associations and unsupported spatial inference.

We also find that the APQ mechanism preserves the model's understanding of the forward-facing view while resolving directional reference ambiguity through a forward visual anchor. Expressions in navigation instructions such as "\textit{turn left}," "\textit{entrance on the right}" typically depend on a specific reference direction. An ERP unrolls the spherical omnidirectional space into a two-dimensional image with horizontal periodicity, where the left and right edges are adjacent in physical space. The model must simultaneously distinguish left and right positions within the image, the robot's current left and right directions, and the reference object or route stage specified by the instruction. If these references are not properly aligned, disorientation can occur even when landmarks are correctly recognized.

After a panoramic query, APQ continues to retain the body-aligned forward view so that the robot's current heading serves as an explicit visual anchor. The model can first determine the current local state from the forward view, and then use its overlap with the co-pose panorama to establish directional correspondence, interpreting newly added landmarks as being to the left, right, or rear relative to the current heading. Let $R_{WP}$ and $R_{WB}$ transform panoramic coordinates and body coordinates into world coordinates, respectively, and let $\mathbf r$ denote the unit ray corresponding to an ERP pixel. For a ray with a non-zero horizontal component, its direction in the body frame is given by
\begin{equation}
    \mathbf r_B=R_{WB}^{\top}R_{WP}\mathbf r,\qquad \beta=\operatorname{atan2}(r_{B,x},-r_{B,z}).
\end{equation}

In these equations, $\beta=0$ corresponds to the body front and positive angles point to the right, illustrating the geometric meaning of the forward anchor without introducing an extra direction-prediction branch. By preserving this visual reference, APQ grounds the correspondence between linguistic directions and the robot's omnidirectional space, mitigating directional reference confusion at the mechanism level.

\section{More Detail about Real-World Experiments}

During real-world deployment, the perception, planning, and control skills run on the CPU, while OrbitVLN performs inference on the GPU. Skill threads can continuously process sensor readings and execution states, and the GPU handles semantic requests independently, so the CPU does not need to pause ongoing state maintenance and control loops while waiting for the model—achieving efficient on-device execution. Moreover, depending on the available hardware at deployment, the system supports both depth-assisted and depth-free exploration modes. Depth mode can use either stereo vision or LiDAR as the geometric source; both require temporal and extrinsic alignment with the panoramic visual stream, with SLAM poses and maps updated by the CPU perception skill. Let the map $M_t$ consist of known free, occupied, and unknown states, let $\mathcal{E}_t$ denote the explored free region connected to the robot, and let $\mathcal{U}_t$ denote the unknown region. The discrete frontier can be written as
\begin{equation}
    \mathcal{F}_t=\{x\in\mathcal{E}_t: \mathcal{N}(x)\cap\mathcal{U}_t\ne\varnothing\}.
\end{equation}

Here, $\mathcal{N}(x)$ denotes the map neighborhood; a frontier is not a known obstacle boundary. The candidate generation skill extracts representative points from connected frontier segments, filters them according to traversable clearance for the robot, path connectivity, candidate spacing, and current visibility, and projects them onto the current view as numbered markers. Stereo vision and LiDAR provide geometric evidence within their respective effective fields of view and sensing ranges, while SLAM and historical maps can support valid decision points farther away.

When only a panoramic camera is available, six candidate directions are defined at equal horizontal azimuth intervals, with $\beta=0$ corresponding to the body front. Candidates are indicated by numbers in the current ERP; the forward crop displays only the numbers falling within the current field of view, while the rest remain accessible via APQ. The vertical position of displayed markers is a visual prompt parameter. The model selects the best candidate direction based on the instruction, history, and currently visible structure, and the control skill converts it into a local turn and a bounded forward motion.

% Additional qualitative results across robotic platforms and challenging illumination conditions are provided in Fig.~\ref{fig:real_sum}, further illustrating the robustness and cross-platform transferability of OrbitVLN.

\section{Multi-Device ERP Mapping and Alignment}
Different panoramic capture devices exhibit substantial variations in lens projection, optical axis distribution, and overlap regions. If a high-level navigation policy relies directly on raw device-specific imagery, changes in the position and appearance of the same omnidirectional landmark across hardware setups increase the complexity of visual interpretation and target localization. To address this, OrbitVLN adopts a body-heading-aligned ERP as a unified observation space, encapsulating device-specific imaging models within a spherical resampling process. Dual-fisheye cameras and multi-camera arrays thus share the same azimuth encoding, candidate projection, and target grounding interfaces. This representation establishes a continuous correspondence from multi-source images to omnidirectional directions and then to executable spatial targets, allowing high-level semantic decision-making to operate around a consistent robot reference frame.

Let the panoramic reference frame be denoted as $\mathcal{P}$, whose $+x$, $+y$, and $+z$ axes point to the right, upward, and backward, respectively, with $-z$ pointing forward. For an ERP of resolution $W \times H$, the azimuth angle $\varphi$ and polar angle $\vartheta$ at zero-indexed pixel center $(u,v)$ are defined as:
\begin{small}
\begin{equation}
    \varphi=2\pi\frac{u+\tfrac12}{W},\quad \vartheta=\pi\frac{v+\tfrac12}{H},\quad \mathbf r_P(u,v)= \begin{bmatrix} -\sin\varphi\sin\vartheta\\ \cos\vartheta\\ \cos\varphi\sin\vartheta \end{bmatrix},
\end{equation}
\end{small}where $\mathbf{r}_P$ is the corresponding unit spherical ray. Unified spherical coordinates provide a shared directional semantics across multi-source vision: target positions in the image are first interpreted as viewing rays relative to the robot's heading, and their spatial positions are subsequently recovered by the geometric skill. This convention is used consistently across APQ forward cropping and panoramic expansion so that local views and full omnidirectional observations maintain the same directional reference. Consider a vision system composed of $M$ imaging units. For the $j$-th camera, denote its intrinsic and distortion parameters by $K_j$ and $D_j$, its rigid transformation to the panoramic reference frame by $(R_{PC_j},\mathbf{t}_{PC_j})$, and its projection function by $\pi_j$. By specifying the corresponding $\pi_j$ for pinhole or fisheye lenses, imaging differences across devices can be uniformly expressed as mappings from spherical rays to source images. Under a shared optical center or a far-field approximation neglecting translation, for each target ERP pixel we first recover the ray and then transform it into the source camera frame:
\begin{equation}
    \mathbf r_{C_j}=R_{PC_j}^{\top}\mathbf r_P,\qquad \mathbf s_j=\pi_j(\mathbf r_{C_j};K_j,D_j).
\end{equation}

Interpolating and sampling the source image at $\mathbf{s}_j$ yields that camera's observation along the target spherical direction. A dual-fisheye system corresponds to two wide-field imaging units, whereas a multi-camera array corresponds to multiple units covering adjacent azimuths; both generate the ERP through the same inverse projection process, differing in calibration parameters, projection functions, and effective coverage regions. Overlapping regions between adjacent lenses provide redundant coverage for building continuous omnidirectional observations. Let $I_j$ denote the source image corresponding to the same reference timestamp, let $m_j(u,v)$ indicate whether the ray falls within the effective field of view and image bounds of the $j$-th camera, and let $\omega_j(u,v)\geq 0$ be the blending weight. Then the valid ERP pixel value can be written as:
\begin{equation}
    P(u,v)= \frac{\sum_j m_j(u,v)\,\omega_j(u,v)\,I_j(\mathbf s_j)} {\sum_j m_j(u,v)\,\omega_j(u,v)}.
\end{equation}

Imaging centers in camera arrays and dual-fisheye systems can be separated by a baseline, causing translational parallax for nearby targets. To handle this, spherical mapping can be extended from directional resampling to three-dimensional position reprojection. If the radial surface distance from the reference center along $\mathbf{r}_P$ is $d$, then:
\begin{equation}
    \mathbf X_P=d\mathbf r_P,
\end{equation}
\begin{equation}
    \mathbf X_{C_j}=R_{PC_j}^{\top} (\mathbf X_P-\mathbf t_{PC_j}),
\end{equation}
\begin{equation}
    \mathbf  s_j=\pi_j(\mathbf X_{C_j};K_j,D_j).
\end{equation}

The unified ERP simultaneously bridges visual localization and spatial execution. When depth is available, candidates and targets are projected and back-projected under consistent definitions of reference center, ray, and distance; when only RGB is available, the ERP still provides unambiguous omnidirectional azimuths. In this way, OrbitVLN accommodates varying levels of geometric perception under a unified visual interface while separating device-specific imaging transformations from high-level semantic reasoning.

\section{OrbitVLN Dataset}
Panoramic navigation requires a model to simultaneously learn omnidirectional evidence interpretation, executable goal selection, and observation-range adjustment. To align training signals with this decision structure, we convert R2R/RxR navigation instructions and reference trajectories into panoramic supervision sequences comprising geometric targets and observation requests. Data construction sequentially establishes correspondences among scene observations, expert goals, view visibility, and model outputs so that route-following supervision simultaneously supports candidate selection, goal localization, and APQ learning.

Specifically, given an instruction $L$ and its reference trajectory, panoramic observations are collected along the expert trajectory in the corresponding simulated scene. At each timestep, the training state consists of an ERP image $P_t$, robot and camera poses, a candidate set $\mathcal{C}_t$, and the preceding visual history. Candidates are extracted from the current observation and exploration state with correspondences between 3D positions and ERP pixels; the reference trajectory is then used to determine the expert goal to select at that state. This construction order gives candidate proposal and expert matching distinct roles: the former characterizes the navigation options available to the robot in the current state, while the latter provides supervision consistent with the instructed route. Reference trajectories and ground-truth goals are used for label generation, and model inputs consist of the instruction, visual history, and current candidate prompts.

To convert a long-horizon reference trajectory into locally executable goals, we densely sample the remaining trajectory and jointly consider path progress, geometric validity, and current visibility. For standard same-floor states, let $\mathcal{R}_t$ denote the set of local reference waypoints and $\ell_t(\mathbf{p})$ denote the cumulative path distance along the reference trajectory from the current state to point $\mathbf{p}$. When valid waypoints exist, the intermediate expert goal is determined by
\begin{equation}
    % i_t^\star= \underset{i\in\mathcal I_t}{\operatorname{arg\,min}} \ d_{\mathrm{geo}}(\mathbf w_{t,i},\mathbf g_t^\star), \qquad d_{\mathrm{geo}}(\mathbf w_{t,i_t^\star},\mathbf g_t^\star)\leq\epsilon.
    \mathbf g_t^\star=
\underset{\mathbf p\in\mathcal R_t}{\operatorname{arg\,max}}
\ \ell_t(\mathbf p),
\qquad \text{s.t.}\quad
\begin{cases}
d_{\min}\leq\ell_t(\mathbf p)\leq d_{\max},\quad\ell_t(\mathbf p)>0,\\
V_t(\mathbf p)=1,\quad A_t(\mathbf p)=1 .
\end{cases}
\end{equation}
Here, $V_t$ indicates that the goal has a valid projection in the current panorama and passes depth-occlusion checks, while $A_t$ indicates that it satisfies traversability and same-floor geometric constraints. Selecting the farthest valid waypoint within these constraints allows local supervision to cover visible route extensions while keeping the goal consistent with current spatial evidence. Subsequently, when the visible candidate set is non-empty, the expert goal is matched to candidates by geodesic distance:
\begin{equation}
    i_t^\star= \underset{i\in\mathcal I_t}{\operatorname{arg\,min}} \ d_{\mathrm{geo}}(\mathbf w_{t,i},\mathbf g_t^\star), \qquad d_{\mathrm{geo}}(\mathbf w_{t,i_t^\star},\mathbf g_t^\star)\leq\epsilon.
\end{equation}
where $\mathcal{I}_t$ is the set of valid candidate indices in the current panorama, $\mathbf{w}_{t,i}$ is the 3D position of candidate $i$, and $\epsilon$ is the matching threshold. When a match succeeds, index supervision links route selection to a currently executable candidate; when no valid match exists but the expert waypoint is visible, its pixel projection serves as supplementary supervision, preserving valid path information not captured by candidate discretization.

Training APQ requires not only accurate navigation targets, but also learning whether current evidence suffices to support those targets. To this end, we construct query labels from the expressibility of the expert goal in the forward view. For states after the first frame, define $\nu_t^F=1$ to indicate that the final navigation label can be directly expressed in the forward view: for a candidate label, its index lies in the forward candidate set; for a pixel label, its projection lies within the forward crop; and a stop label can be directly expressed. The corresponding query supervision is:
\begin{equation}
    q_t^\star=1-\nu_t^F,\qquad t>0 .
\end{equation}

When $q_t^\star=0$, the model predicts the navigation output directly from the instruction, history, and forward view; when $q_t^\star=1$, the supervision sequence first requires the model to output a panoramic supplementation request, then supplements the full ERP from the same observation timestep, and predicts the final goal. The first frame directly uses the panorama to establish initial omnidirectional context. This formulation converts whether the target's direction is already covered by the current input into observation-access supervision without requiring extra manual annotations of query timing. Because the forward view and panorama come from the same state and the final expert goal remains consistent across both rounds, the newly added information in the second round corresponds to an explicit field-of-view expansion. The model thus learns to complete decisions when forward evidence is sufficient and to actively expand its observation range when evidence from other directions is needed.

\section{Limitations and Future Work}
The training of current methods primarily relies on R2R~\cite{r2r} and RxR~\cite{rxr}, whose scene coverage and visual distribution remain insufficient to fully reflect the complexity of real-world deployment environments. Although these two datasets provide rich navigation instructions and trajectory supervision, large-scale real-world omnidirectional observations, language instructions, and robot execution trajectories are still scarce, limiting the model's adaptability to variations in environmental layouts, object appearances, and imaging conditions. While panoramic observations expand visual coverage, the acquisition of effective visual evidence still depends on image quality. Future work will incorporate larger-scale and more diverse real-world scene data for training, expanding the coverage of environment types, navigation tasks, and illumination conditions. We plan to collect panoramic observations, navigation instructions, and robot execution trajectories with consistent spatiotemporal correspondence, enabling the model to learn landmark identification, omnidirectional spatial relationships, and action selection from real-world interactions. To address extreme lighting conditions, training samples in low-light, backlit, and light-dark transition scenarios will be increased, combined with illumination augmentation to enhance the model's adaptability to visual degradation.

% {
%     \small
%     \bibliographystyle{ieeenat_fullname}
%     \bibliography{main}
% }


\end{document}